\ifdefined\XeTeXversion\else\ifdefined\directlua\else\pdfoutput=1\fi\fi
\RequirePackage{fix-cm}
\documentclass[10pt,twocolumn,letterpaper]{article}
\ifdefined\pdfminorversion
\fi
\usepackage[T1]{fontenc}
\usepackage{times}
\usepackage[letterpaper,hmargin=0.8in,vmargin=0.9in,columnsep=0.31in]{geometry}
\usepackage{graphicx,amsmath,amssymb,booktabs,array,microtype}
\usepackage[dvipsnames]{xcolor}
\usepackage[font=small,labelsep=period]{caption}
\usepackage{enumitem}
\usepackage[numbers,sort&compress]{natbib}
\usepackage{chapterbib}
\usepackage[hyphens]{url}
\definecolor{linkink}{HTML}{225B88}
\usepackage[colorlinks,allcolors=linkink,breaklinks,hypertexnames=false]{hyperref}
\setlist[itemize]{noitemsep,leftmargin=*,topsep=0pt}
\DeclareRobustCommand{\figtabref}[1]{\textcolor{linkink}{#1}}
\DeclareRobustCommand{\modelcite}[1]{\cite{#1}}
\AtBeginDocument{\bibpunct{\textcolor{linkink}{[}}{\textcolor{linkink}{]}}{,}{n}{}{,}}

\makeatletter
\newcommand{\titleblock}{{\fontsize{16}{18}\selectfont\bfseries\papertitle\par}}
\renewcommand{\maketitle}{
  \twocolumn[{
    \centering
    \titleblock
    \vspace{10pt}
    {\large\@author\par}
    \vspace{7pt}
    {\normalsize\affiliations\par}
    \vspace{4pt}
    {\small\authorroles\par}
    \vspace{16pt}
  }]
}
\newcommand{\maketitlesupplementary}{
  \twocolumn[{
    \centering
    \titleblock
    \vspace{7pt}
    {\large\bfseries Supplementary Material\par}
    \vspace{14pt}
  }]
}
\renewcommand{\section}{\@startsection{section}{1}{0pt}{-10pt plus -2pt minus -2pt}{7pt}{\large\bfseries}}
\renewcommand{\subsection}{\@startsection{subsection}{2}{0pt}{-8pt plus -2pt minus -2pt}{5pt}{\fontsize{11}{13}\selectfont\bfseries}}
\renewcommand{\subsubsection}{\@startsection{subsubsection}{3}{0pt}{-6pt plus -2pt minus -2pt}{4pt}{\normalsize\bfseries}}
\makeatother
\renewenvironment{abstract}{\centerline{\large\bfseries Abstract}\vspace{9pt}\noindent\itshape\ignorespaces}{\par\vspace{8pt}}

\newcommand{\papertitle}{HistoRefiner: Environment Reasoning on Cross-Patch Tissue Structures for Histopathology Segmentation Refinement}
\title{\papertitle}
\author{
  Ying Cao$^{1,*}$ \quad Bingxue Wang$^{2,*}$ \quad Yingying Cao$^{3}$ \quad Linyao Li$^{1}$\\[3pt]
  Ziwei Nie$^{1}$ \quad Luying Gui$^{2,\dagger}$ \quad Xiaoping Yang$^{1,\dagger}$
}
\newcommand{\affiliations}{
  $^{1}$School of Mathematics, Nanjing University, Nanjing, China\\
  $^{2}$School of Mathematics and Statistics, Nanjing University of Science and Technology, Nanjing, China\\
  $^{3}$Jiangsu Province Hospital of Chinese Medicine, Nanjing University of Chinese Medicine, Nanjing, China
}
\newcommand{\authorroles}{
  $^{*}$These authors contributed equally as co-first authors.\\[2pt]
  $^{\dagger}$Corresponding authors: Luying Gui (\href{mailto:ly.gui@njust.edu.cn}{ly.gui@njust.edu.cn}) and Xiaoping Yang (\href{mailto:xpyang@nju.edu.cn}{xpyang@nju.edu.cn}).
}
\date{}
\hypersetup{
  pdftitle={\papertitle},
  pdfauthor={Ying Cao, Bingxue Wang, Yingying Cao, Linyao Li, Ziwei Nie, Luying Gui, Xiaoping Yang}
}

\begin{document}
\maketitle
\raggedbottom
\suppressfloats[t]
\begin{abstract}
Histopathological tissue segmentation suffers from class confusion due to inter-class similarity and intra-class heterogeneity, while patch-based inference disrupts predicted tissue continuity and limits \textcolor{black}{surrounding tissue context}, causing cross-patch inconsistencies. We propose HistoRefiner, a segmenter-agnostic post-hoc framework for \textcolor{black}{structure-level semantic refinement.} Specifically, HistoRefiner identifies priority-ordered confusion groups from \textcolor{black}{visual affinity and confusion rates}, constructs topology-aware cross-patch structural units through group-specific merging or separation, and refines predictions by combining each unit's intrinsic representation with multi-scale environmental context. Experiments on 11-class pancreatic cancer segmentation demonstrate consistent improvements across six base segmenters on one internal cohort and strong generalization to two external cohorts, with an average Dice gain of 11.77 percentage points on confusable \textcolor{black}{ductal epithelial classes---tumor, pancreatic intraepithelial neoplasia (PanIN), and duct---}across the three cohorts. Evaluation on the public TIGER breast cancer benchmark further supports cross-organ applicability.
\end{abstract}

\begin{figure}[t]
  \centering
  \includegraphics[width=\columnwidth]{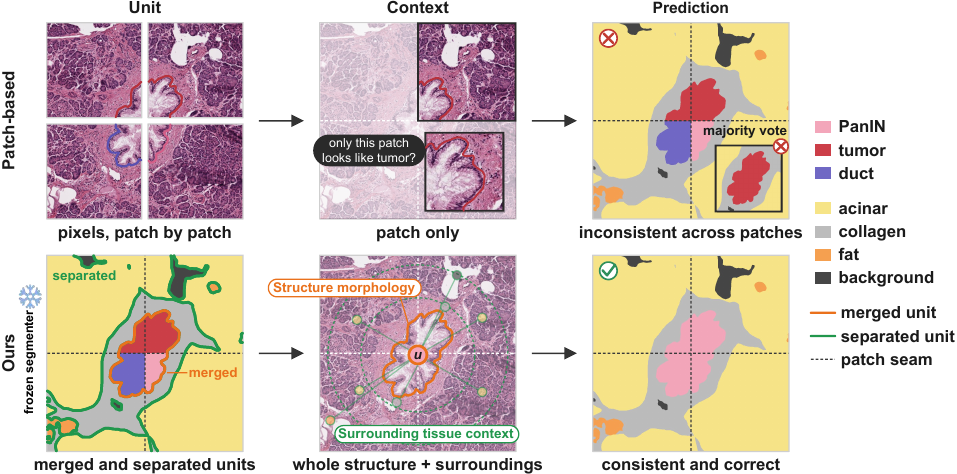}
  \caption{\textbf{Motivation for HistoRefiner.} Schematic illustration of pancreatic cancer histopathology segmentation. \textbf{Top:} Inter-class tissue similarity and patch-based prediction lead to cross-patch label inconsistencies that majority voting may fail to correct. \textbf{Bottom:} HistoRefiner constructs cross-patch \emph{merged} and \emph{separated} units for structure--environment joint semantic refinement.}
  \label{fig:motivation}
\end{figure}

\section{Introduction}
\label{sec:introduction}
\textcolor{black}{Histopathological tissue segmentation provides quantitative support for tumor diagnosis, staging, and microenvironment analysis~\cite{srinidhi2021survey,kiemen2022coda,matos2026codavision}. Because whole-slide images (WSIs) have gigapixel resolutions, standard pipelines partition slides into independent patches to keep computation tractable. However, histopathological tissues exhibit pronounced inter-class similarity and intra-class heterogeneity~\cite{srinidhi2021survey}, where accurate identification requires both intact cross-patch anatomical structures and surrounding tissue context. For example, in pancreatic histopathology~\cite{gao2022automatic}, invasive ductal carcinoma (tumor), pancreatic intraepithelial neoplasia (PanIN), and normal ducts share similar local ductal epithelial morphology; pathologists differentiate them by inspecting complete ductal architecture alongside the surrounding microenvironment (e.g., acinar-rich parenchyma versus desmoplastic stroma with necrotic or neurovascular involvement), whereas independent patch-wise inference severs cross-patch structures and causes severe mutual misclassification~\cite{hruban2014pancreas,basturk2015panin,kriegsmann2021deep} (Figure~\figtabref{\ref{fig:motivation}}). Although \textcolor{black}{weakly supervised multiple instance learning~\cite{campanella2019clinical,ilse2018attentionmil,lu2021clam}, correlated or hierarchical slide Transformers~\cite{shao2021transmil,chen2022hipt,xu2024gigapath}, and cellular graph Transformers~\cite{nakhli2023amigo} aggregate local patch or cell features across slides, they compress them into slide- or patient-level} representations rather than producing dense pixel-level predictions. On the other hand, context-aware segmentation networks incorporate broader tissue context through multi-resolution branches or neighboring-patch feature memory, yet such information is typically fused within the segmentation network~\cite{vanrijthoven2021hooknet,yang2025mftrans,ester2023valuing}. Therefore, how to perform structure-level semantic refinement on existing segmentation predictions by combining cross-patch tissue structures with their surrounding environment---without modifying the base segmenter---remains an open problem.}

\textcolor{black}{To address these challenges, we propose HistoRefiner, a segmenter-agnostic post-hoc framework that performs structure-level semantic refinement using initial predictions from a frozen base segmenter and visual features from a frozen pathology foundation model. A central challenge is to organize pixel-level predictions into coherent tissue units across patch boundaries while preserving boundaries between different tissues. Inspired by the \emph{thing/stuff} distinction in panoptic segmentation~\cite{kirillov2019panoptic,caesar2018cocostuff}, we distinguish tissue classes based on their spatial organization: ducts, vessels, and nerves typically form bounded, separable structures (\emph{thing}), whereas acinar parenchyma, necrosis, and collagen tend to form continuous or diffuse regions (\emph{stuff}). Existing histopathology methods commonly perform semantic segmentation of tissue regions~\cite{amgad2019structured,xu2025co} or instance segmentation of nuclei~\cite{graham2019hovernet,horst2024cellvit}, but these formulations do not explicitly account for differences in tissue connectivity and boundary closure when constructing units for cross-patch refinement. HistoRefiner therefore assigns a task-specific \emph{thing/stuff} property to each tissue class, identifies and ranks confusion groups using training-set statistics, and routes \emph{thing}-only and \emph{stuff}-involved groups to \emph{merged} and \emph{separated} branches, respectively, to construct cross-patch structural units. It then refines their semantic predictions by combining intrinsic structural features with multi-scale environmental context through gated residual classification.}

\textcolor{black}{We evaluate HistoRefiner on pancreatic cancer histopathology, characterized by abundant desmoplastic stroma and substantial morphological confusion among ductal structures~\cite{hruban2014pancreas,basturk2015panin}. \textcolor{black}{We assembled three pancreatic cancer cohorts comprising 976 regions of interest (ROIs) from 283 patients. Pathologists annotated all three cohorts at the pixel level using the same set of 11 tissue classes. We evaluated HistoRefiner with six base segmenters on the internal DT cohort and tested cross-cohort generalization on two external cohorts, SZ and The Cancer Genome Atlas Pancreatic Adenocarcinoma (TCGA-PAAD)~\cite{tcga2017paad}, without further tuning.} We further evaluate cross-organ applicability by adapting HistoRefiner to six-class tissue segmentation on the public TIGER breast cancer benchmark~\cite{rijthoven2026analysis,amgad2019structured}.}

\begingroup
\setlength{\parskip}{0pt}
\noindent The main contributions of this work are summarized as follows:
\makeatletter
\let\contributionlistdefaults\@listi
\def\@listi{\contributionlistdefaults\topsep=0pt\partopsep=0pt\parsep=0pt\itemsep=2pt}
\makeatother
\begin{itemize}
\item \textcolor{black}{We propose HistoRefiner, a segmenter-agnostic post-hoc \textcolor{black}{framework} that pairs initial predictions with frozen foundation model features to \textcolor{black}{refine cross-patch inconsistencies and local class confusion.}}
\item \textcolor{black}{We introduce topology-aware confusion routing, constructing cross-patch \emph{merged} units for pure-\emph{thing} groups and \emph{separated} units for \emph{stuff}-involved groups to reconnect fragmented structures while preserving tissue boundaries.}
\item \textcolor{black}{We develop a structure--environment joint reasoning mechanism that integrates intrinsic features of candidate structures with \textcolor{black}{multi-scale environmental context} via gated residual classification to \textcolor{black}{distinguish morphologically similar tissues}.}
\end{itemize}
\endgroup

\begin{figure*}[t]
  \centering
  \includegraphics[width=0.99\textwidth]{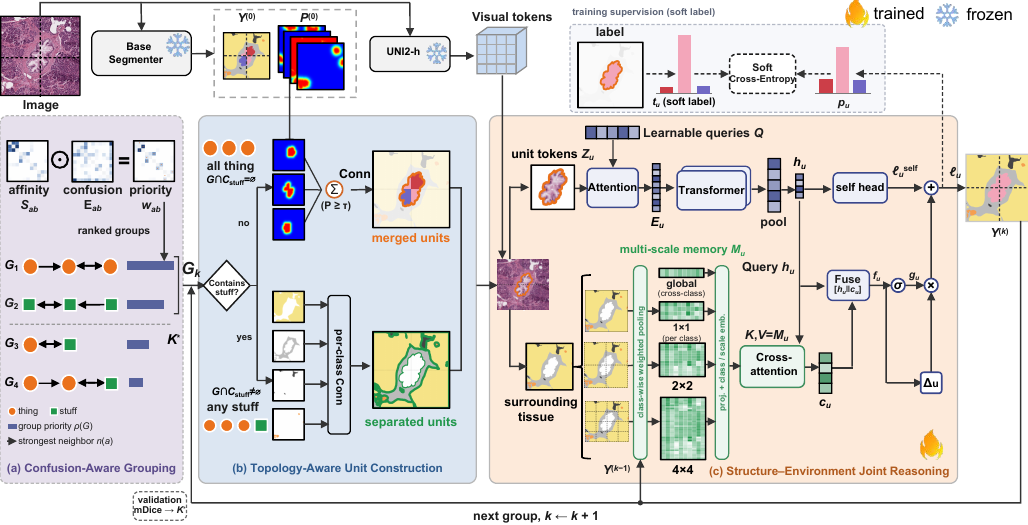}
  \caption{\textbf{Overview of HistoRefiner.} The framework iteratively performs structure-level semantic refinement using initial predictions from a frozen base segmenter and visual features from a frozen pathology encoder. \textbf{(a) Confusion-aware grouping:} Identifies and ranks confusing class groups based on \textcolor{black}{inter-class visual affinity and confusion rates}. \textbf{(b) Topology-aware unit construction:} Routes each confusion group to the \emph{merged} or \emph{separated} branch according to the \emph{thing/stuff} properties of its member classes to construct cross-patch \emph{merged} or \emph{separated} units. \textbf{(c) Structure--environment joint reasoning:} Aggregates visual features within each unit, retrieves multi-scale tissue context, and refines class predictions through gated residual correction.}
  \label{fig:overview}
\end{figure*}

\section{Related Work}
\label{sec:related}
\subsection{Refinement for Semantic Segmentation}

\textcolor{black}{Segmentation refinement aims to improve initial predictions through additional processing. Early approaches focus on modeling pixel relationships and propagating labels, such as DenseCRF~\cite{krahenbuhl2011densecrf}, which encourages label consistency using color and spatial cues, and PPAC~\cite{wannenwetsch2020ppac}, which performs pixel-adaptive propagation. Learning-based methods further explore refinement at different levels, including point-wise prediction at uncertain locations in PointRend~\cite{kirillov2020pointrend}, boundary correction in SegFix~\cite{yuan2020segfix}, global-to-local refinement in CascadePSP~\cite{cheng2020cascadepsp}, and discrete diffusion refinement in SegRefiner~\cite{wang2023segrefiner}. More recently, SAMRefiner~\cite{lin2025samrefiner} and PromptMoE~\cite{price2026promptmoe} derive prompts from initial masks to guide \textcolor{black}{Segment Anything Model (SAM)}-based refinement. In histopathology, HistoCRF~\cite{11460329} combines conditional random fields with expert feedback to refine patch-level class predictions. These methods primarily improve predictions at the pixel, boundary, mask, or patch-label level. However, semantic confusion in fine-grained multi-tissue segmentation often involves complete tissue structures spanning multiple patches and their surrounding context. To address this challenge, HistoRefiner performs structure-level semantic refinement by constructing topology-aware cross-patch tissue units based on class confusion and integrating their intrinsic features with multi-scale environmental context.
}

\subsection{Context Modeling for Histopathology Image Segmentation}

\textcolor{black}{Cross-patch relationships and surrounding tissue context provide important information for histopathological image segmentation. Pathology foundation encoders~\cite{chen2024uni,lu2024visual} extract strong patch-level features, while \textcolor{black}{weakly supervised multiple instance learning~\cite{campanella2019clinical,ilse2018attentionmil,lu2021clam}, inter-patch Transformers such as TransMIL~\cite{shao2021transmil}, HIPT~\cite{chen2022hipt}, and Prov-GigaPath~\cite{xu2024gigapath}, and the cellular graph Transformer AMIGO~\cite{nakhli2023amigo} aggregate local features primarily for slide- or patient-level} analysis. For tissue segmentation, SegGini~\cite{anklin2021learning} reasons over tissue graphs, Valuing Vicinity~\cite{ester2023valuing} incorporates neighboring patch features through a memory bank, multi-magnification networks~\cite{vanrijthoven2021hooknet,yang2025mftrans} fuse information across scales, and MegaSeg~\cite{kaura2026megaseg} uses streaming convolutions to process images up to \textcolor{black}{67~megapixels (MP)}. These approaches mainly incorporate contextual information during segmentation prediction. HistoRefiner instead decouples patch-wise segmentation from ROI-level structural reasoning. By reusing initial predictions from a frozen base segmenter and features from a frozen pathology foundation model, HistoRefiner performs multi-scale environmental reasoning over cross-patch structural units, refining variable-sized megapixel ROIs up to 78.36~MP without retraining the base segmenter.}

\section{Method}
\label{sec:method}

\subsection{Overview}
\label{sec:overview}

Given an ROI image $\mathbf{X}\in\mathbb{R}^{H\times W\times 3}$ \textcolor{black}{of height $H$ and width $W$}, let $\Omega$ denote the set of valid pixels and $\mathcal{C}=\{1,\dots,C\}$ the semantic classes. Inspired by panoptic segmentation~\cite{kirillov2019panoptic,caesar2018cocostuff,kirillov2019panopticfpn,cheng2020panopticdeeplab}, we define a task-specific morphological partition of $\mathcal{C}$ prior to training: classes predominantly forming spatially distinct, bounded tissue structures are assigned to $\mathcal{C}_{\mathrm{thing}}$ (e.g., ducts, vessels, and nerves), whereas classes forming confluent or diffusely distributed tissue regions are assigned to $\mathcal{C}_{\mathrm{stuff}}$ (e.g., necrosis and collagen). As shown in Figure~\figtabref{\ref{fig:overview}}, HistoRefiner takes only the outputs of two frozen models: (1) the initial hard label map $Y^{(0)}:\Omega\to\mathcal{C}$ and pixel-level probability map $P^{(0)}:\Omega\to[0,1]^{C}$ \textcolor{black}{($P_c^{(0)}(x)$ denoting the initial probability of class $c$ at pixel $x$)} from a frozen base segmenter; and (2) grid-level visual tokens $\{\mathbf{x}_t\}$ ($\mathbf{x}_t\in\mathbb{R}^{d_0}$ for grid cell $R_t\subset\Omega$) extracted by a frozen pathology foundation model pretrained via the self-supervised UNI framework~\cite{chen2024uni} (using the official released UNI2-h weights~\cite{mahmoodlab2025uni2}).

\textcolor{black}{Patch-wise predictions and visual tokens are registered to their original ROI coordinates. HistoRefiner organizes initial predictions into cross-patch candidate structural units and builds multi-scale tissue context from pooled visual features. By performing feature aggregation and semantic refinement at the unit level, it reduces dense pixel-wise feature computation and efficiently refines megapixel ROIs of varying sizes.}

HistoRefiner first ranks \textcolor{black}{$M$} priority-ordered confusion groups $G_1,\dots,G_M$ from training-set statistics (Section~\figtabref{\ref{sec:grouping}}). At iteration $k$, it constructs topology-aware cross-patch candidate units $\mathcal{U}_k$ for $G_k$ (Section~\figtabref{\ref{sec:units}}) and jointly reasons over each unit's intrinsic representation $\mathbf{h}_u$ and multi-scale environmental context $\mathbf{c}_u$ to update predictions via gated residual classification (Section~\figtabref{\ref{sec:reasoning}}):

\begin{equation}
\begin{aligned}
Y^{(k)} &= \mathcal{R}_{\theta_k}\!\left(Y^{(k-1)};\, G_k,\, P^{(0)},\, \{\mathbf{x}_t\}\right),\\
&\qquad k = 1, 2, \dots, K^{*},
\end{aligned}
\label{eq:recursion}
\end{equation}

\noindent where $\mathcal{R}_{\theta_k}$ denotes the refinement operator with learnable parameters $\theta_k$, and $K^{*}$ is the optimal iteration count selected on the validation set, yielding \textcolor{black}{the} final prediction $Y^{(K^{*})}$.

\subsection{Confusion-Aware Grouping}
\label{sec:grouping}

Since baseline prediction errors concentrate among certain morphologically similar classes, jointly reclassifying all classes at every round adds computation and risks disturbing high-confidence predictions. We therefore identify and rank confusing class groups $(G_1,\ldots,G_M)$ by combining \textcolor{black}{inter-class visual affinity and confusion rates} on the training set \textcolor{black}{(Figure~\figtabref{\ref{fig:overview}}(a))}.

\textcolor{black}{Inspired by multi-prototype modeling in PBIP~\cite{tang2025pbip} for intra-class variation across patients and grades, we represent each training class $a$ with $M_a\ge 1$ prototypes $\{\boldsymbol{\mu}_{a,m}\}_{m=1}^{M_a}$ and patient-balanced proportions $\pi_{a,m}$ ($\sum_m\pi_{a,m}=1$; prototype details in the Supplementary Material).}

\begin{figure}[!t]
  \centering
  \includegraphics[width=\columnwidth,trim=3bp 5.01bp 231.5bp 4.51bp,clip]{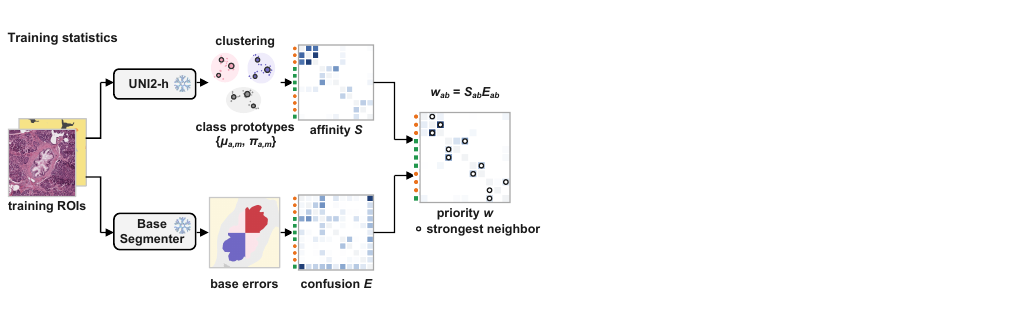}
  \caption{\textcolor{black}{Construction of Pairwise Confusion Priorities.} \textcolor{black}{Visual affinity $S$ from class prototypes $\{\boldsymbol{\mu}_{a,m},\pi_{a,m}\}$ and bidirectional confusion $E$ from base errors form priority $w$ ($w_{ab}=S_{ab}E_{ab}$) for strongest-neighbor grouping.}}
  \label{fig:confusion_aware_grouping}
\end{figure}

\begin{samepage}
\noindent The symmetric visual affinity $S_{ab}$ between classes $a$ and $b$ is defined as:
\begin{equation}
\begin{aligned}
A_{a\to b}
&=\sum_{m=1}^{M_a}\pi_{a,m}
\max_{1\le n\le M_b}
\cos(\boldsymbol{\mu}_{a,m},\boldsymbol{\mu}_{b,n}),\\
S_{ab}
&=\sqrt{[A_{a\to b}]_+[A_{b\to a}]_+},
\end{aligned}
\label{eq:affinity}
\end{equation}
\end{samepage}
where $[\cdot]_+=\max(\cdot,0)$. Because visual similarity alone does not imply mutual misclassification, we further compute the bidirectional confusion rate $E_{ab}$ from training-set pixel confusion counts $N_{a\to b}$ (ground-truth class $a$ predicted as class $b$):
\begin{equation}
E_{ab}
=
\sqrt{
\frac{N_{a\to b}}{\sum_{c\in\mathcal{C}}N_{a\to c}}
\cdot
\frac{N_{b\to a}}{\sum_{c\in\mathcal{C}}N_{b\to c}}
},
\qquad a\neq b.
\label{eq:bidirectional_confusion}
\end{equation}
We define the pairwise confusion priority as $w_{ab}=S_{ab}E_{ab}$ ($w_{aa}=0$\textcolor{black}{, Eqs.~\figtabref{\eqref{eq:affinity}}--\figtabref{\eqref{eq:bidirectional_confusion}}}), which prioritizes class pairs that are both visually similar and frequently misclassified as each other \textcolor{black}{(Figure~\figtabref{\ref{fig:confusion_aware_grouping}})}. Using a threshold-free strongest-neighbor strategy, each class $a$ connects to $n(a)=\arg\max_{b\neq a}w_{ab}$ (for $w_{a,n(a)}>0$) as an undirected edge; extracting connected components yields disjoint confusion groups. Each non-singleton group $G$ is ranked in descending order of its average strongest-edge weight:
\begin{equation}
\rho(G)=\frac{1}{|G|}\sum_{a\in G}w_{a,n(a)},
\label{eq:group_priority}
\end{equation}
producing the refinement sequence $G_1,G_2,\dots,G_M$.

\subsection{Topology-Aware Unit Construction}
\label{sec:units}

\textcolor{black}{Given target group $G_k$ at iteration $k$, the choice of unit construction branch is determined by the class properties within $G_k$, balancing structural recovery and boundary preservation. When $G_k$ contains only \emph{thing} classes ($G_k \cap \mathcal{C}_{\mathrm{stuff}} = \textcolor{black}{\varnothing}$), patch-wise inference may assign different parts of the same bounded tissue structure to different classes within $G_k$, causing fragmentation across patch seams. Although their predicted labels differ, their summed probability over $G_k$ may remain high. The \emph{merged} branch therefore thresholds the summed in-group probability (\textcolor{black}{$\smash[b]{\sum_{c\in G_k}} P_c^{(0)}(x) \ge \tau$}) before connected-component extraction ($\operatorname{Conn}$) to construct merged candidate units across patch boundaries. Conversely, when $G_k$ contains any \emph{stuff} class ($G_k \cap \mathcal{C}_{\mathrm{stuff}} \neq \textcolor{black}{\varnothing}$), cross-class probability merging may obscure genuine tissue boundaries; the \emph{separated} branch thus extracts connected components separately for each class from the previous label map $Y^{(k-1)}$ to construct separated units:}
\begin{equation}
\thinmuskip=1mu\medmuskip=2mu\thickmuskip=3mu
\mathcal{U}_k =
\begin{cases}
\begin{aligned}
&\operatorname{Conn}\!\Bigl(
\Bigl\{x\in\Omega\mid
\textstyle\sum_{c\in G_k}P_c^{(0)}(x)\geq\tau
\Bigr\}\Bigr),\\
&\quad\text{if }G_k\cap\mathcal{C}_{\mathrm{stuff}}=\varnothing\ (\text{\emph{merged}}),
\end{aligned}\\[8pt]
\begin{aligned}
&\textstyle\bigcup_{c\in G_k}
\operatorname{Conn}\!\Bigl(
\bigl\{x\in\Omega\mid Y^{(k-1)}(x)=c\bigr\}
\Bigr),\\
&\quad\text{if }G_k\cap\mathcal{C}_{\mathrm{stuff}}\neq\varnothing\ (\text{\emph{separated}}).
\end{aligned}
\end{cases}
\label{eq:units}
\end{equation}
\textcolor{black}{Here, $\operatorname{Conn}(\cdot)$ extracts 8-connected components across the ROI, and $\tau$ is a probability threshold. For each candidate unit $u\in\mathcal{U}_k$ with pixel support $\Omega_u\subseteq\Omega$, we collect the UNI2-h tokens whose corresponding spatial regions $R_t$ overlap with $\Omega_u$, denoted as \textcolor{black}{$\mathcal{X}_u$}$=\{\mathbf{x}_t\}_{t\in\mathcal{T}_u}$ ($\mathcal{T}_u=\{t\mid|\Omega_u\cap R_t|>0\}$), along with their unit coverage ratios $\mathbf{r}_u=(r_{u,t})_{t\in\mathcal{T}_u}$, where $r_{u,t}=|\Omega_u\cap R_t|/|R_t|$.}

\subsection{Structure--Environment Joint Reasoning}
\label{sec:reasoning}

\paragraph{Structural Feature Aggregation.}
The \emph{merged} and \emph{separated} branches share the same reasoning architecture with independent parameters $\theta_k$. Because candidate units vary in token count $|\mathcal{T}_u|$ and boundary tokens partially overlap adjacent tissues, we project \textcolor{black}{$\mathcal{X}_u$} into $\mathbf{Z}_u\in\mathbb{R}^{|\mathcal{T}_u|\times d}$ via LayerNorm, a linear layer, and GELU, and adopt $L$ Perceiver-style learnable queries $\mathbf{Q}\in\mathbb{R}^{L\times d}$~\cite{jaegle2021perceiver} to aggregate variable-length tokens via coverage-biased multi-head cross-attention~\cite{vaswani2017attention}, followed by a two-layer Transformer encoder and attention pooling to obtain the unit representation $\mathbf{h}_u\in\mathbb{R}^{d}$:
\begin{equation}
\begin{aligned}
\mathbf{E}_u
&= \operatorname{CrossAttn}(\mathbf{Q},\mathbf{Z}_u;\mathbf{r}_u),\\
\mathbf{h}_u
&= \operatorname{AttnPool}\left(
\operatorname{TransformerEnc}_{2}(\mathbf{E}_u)
\right),
\end{aligned}
\label{eq:self_encoding}
\end{equation}
where $\mathbf{r}_u$ \textcolor{black}{down-weights low-coverage boundary tokens by adding $\log r_{u,t}$ to attention logits (attention details in the Supplementary Material)}.

\paragraph{\textcolor{black}{Multi-Scale Environmental Memory and Retrieval.}}
\textcolor{black}{When delineating diagnostic ROIs, pathologists typically frame target structures of interest together with their surrounding microenvironment, naturally adjusting the ROI extent to the anatomical scale of those structures. Partitioning each ROI into relative $1\times1$, $2\times2$, and $4\times4$ spatial grids (plus a global cross-class item) therefore scales the physical receptive field of each grid cell with the target anatomy, yielding scale-adaptive multi-range environmental features.} To focus environmental modeling on surrounding tissues outside the target structure, the \emph{merged} branch aggregates context from regions outside the current confusion group $G_k$, while the \emph{separated} branch aggregates context from surrounding regions outside the current unit $\Omega_u$. Within each grid cell, token features are \textcolor{black}{weighted-pooled by environmental class pixel counts} to form environmental features $\mathbf{v}_j$, which are projected and combined with class and scale embeddings ($\operatorname{Emb}_{\textcolor{black}{\mathrm{cls}}},\operatorname{Emb}_{\textcolor{black}{\mathrm{scale}}}$) to form the memory bank $\mathbf{M}_u=\{\mathbf{m}_j\}$. Using $\mathbf{h}_u$ as \textcolor{black}{the} query, cross-attention retrieves the environmental representation $\mathbf{c}_u\in\mathbb{R}^{d}$:
\begin{equation}
\begin{aligned}
\mathbf{m}_j
&=\varphi_m(\mathbf{v}_j)
+\operatorname{Emb}_{\textcolor{black}{\mathrm{cls}}}(c_j)
+\operatorname{Emb}_{\textcolor{black}{\mathrm{scale}}}(s_j),\\
\mathbf{c}_u
&=\operatorname{CrossAttn}(\mathbf{h}_u,\mathbf{M}_u),
\end{aligned}
\label{eq:context_retrieval}
\end{equation}
where $\varphi_m$ is a projection block (LayerNorm, linear layer, and GELU), and $c_j, s_j$ denote the class and scale indices.

\paragraph{Gated Residual Classification.}
\textcolor{black}{Final classification combines a unit's intrinsic morphological representation $\mathbf{h}_u$ with its surrounding environmental context $\mathbf{c}_u$ through an adaptive gating mechanism, allowing the model to adjust the influence of contextual information when different tissue structures share similar surroundings.} To balance intrinsic and environmental evidence, we first compute intrinsic logits $\boldsymbol{\ell}_u^{\mathrm{self}}=\operatorname{MLP}_{\textcolor{black}{\mathrm{self}}}(\mathbf{h}_u)$ from $\mathbf{h}_u$ alone. \textcolor{black}{We concatenate $\mathbf{h}_u$ and $\mathbf{c}_u$ along the feature dimension ($\Vert$) and apply the learnable fusion module $\operatorname{Fuse}$ to obtain $\mathbf{f}_u\in\mathbb{R}^{d}$. From $\mathbf{f}_u$, we predict the environmental residual $\boldsymbol{\Delta}_u=\operatorname{Linear}_{\Delta}(\mathbf{f}_u)$ and its gate $g_u=\sigma(\operatorname{Linear}_g(\mathbf{f}_u))\in(0,1)$\textcolor{black}{, where $\sigma(\cdot)$ denotes the sigmoid function}:}
\begin{equation}
\begin{aligned}
\mathbf{f}_u
&=\operatorname{Fuse}([\mathbf{h}_u\Vert\mathbf{c}_u]),\\
\boldsymbol{\ell}_u
&=\boldsymbol{\ell}_u^{\mathrm{self}}+g_u\boldsymbol{\Delta}_u\textcolor{black}{.}
\end{aligned}
\label{eq:gated_residual}
\end{equation}
The decision space is $\mathcal{A}_k=G_k$ for the \emph{merged} branch, and $\mathcal{A}_k=G_k\cup\{\mathrm{keep}\}$ for the \emph{separated} branch to avoid forced reassignment when a region should retain its previous label. Writing the top decision $\hat{a}_u=\arg\max_{a\in\mathcal{A}_k}\ell_{u,a}$ back to the entire unit $\Omega_u$ (or retaining $Y^{(k-1)}$ if $\hat{a}_u=\mathrm{keep}$) enforces coherent class predictions across patch boundaries, yielding $Y^{(k)}$.

\subsection{Optimization Objectives}
\label{sec:objective}

\paragraph{Soft Label Loss and Iterative Stopping.}
\textcolor{black}{Although unit-level write-back ensures consistent predictions across patch boundaries, candidate units constructed from initial predictions may contain pixels from different ground-truth classes. We therefore use soft labels $\mathbf{t}_u=(t_{u,a})_{a\in\mathcal{A}_k}$ instead of single hard labels to supervise $\mathbf{p}_u=\operatorname{Softmax}(\boldsymbol{\ell}_u)$, allowing the training process to account for the class composition within each unit.} For both \emph{merged} and \emph{separated} units, $\mathbf{t}_u$ is obtained by normalizing the ground-truth pixel proportions over the decision space $\mathcal{A}_k$ within $\Omega_u$ (where out-of-group pixels in \emph{separated} units are assigned to the $\mathrm{keep}$ action). Each iteration $k$ is optimized with the unit-level soft cross-entropy loss over batch $\mathcal{B}$:
\begin{equation}
\mathcal{L}_{\mathrm{soft\text{-}CE}}^{(k)}
=
-\frac{1}{|\mathcal{B}|}
\sum_{u\in\mathcal{B}}
\sum_{a\in\mathcal{A}_k}
t_{u,a}\log p_{u,a}.
\label{eq:loss}
\end{equation}
Refinement networks are trained sequentially along $G_1,\dots,G_M$ with preceding stages frozen. After each round $k$ \textcolor{black}{(Eq.~\figtabref{\eqref{eq:recursion}})}, we evaluate the overall validation \textcolor{black}{mean Dice similarity coefficient (mDice)} across all classes: if $Y^{(k)}$ improves over $Y^{(k-1)}$, we proceed to round $k+1$; otherwise, training terminates and restores the best validation prefix $Y^{(K^*)}$.

\section{Experiments}
\label{sec:experiments}

\subsection{Experimental Settings}

\paragraph{Datasets.}
\textcolor{black}{We construct three pixel-level annotated pancreatic cancer cohorts to evaluate HistoRefiner: two hospital cohorts---internal DT (596 ROIs from 143 patients) and external SZ (150 ROIs from 56 patients), both with \textcolor{black}{institutional review board (IRB)} approval and waived informed consent for retrospective study---and an external TCGA-PAAD cohort~\cite{tcga2017paad} (230 newly annotated ROIs from 84 patients). Pathologists select ROIs around target structures and surrounding tissues (mean areas: 9.69, 12.64, and 6.23~MP on DT, SZ, and TCGA; up to $8{,}319\times9{,}419$ pixels, 78.36~MP), with pixel-level labels by two pathologists reviewed by a third. All cohorts share 11 classes partitioned into $\mathcal{C}_{\mathrm{thing}}$ (tumor, PanIN, duct, vessel, nerve, islet) and $\mathcal{C}_{\mathrm{stuff}}$ (background, acinar, fat, necrosis, collagen). \textcolor{black}{Because many tumors in our cohorts contain well-differentiated invasive glands that closely resemble PanIN and normal ducts, we assign the tumor class to $\mathcal{C}_{\mathrm{thing}}$.} All ROIs are tiled into $512\times512$ patches at $20\times$ magnification with spatial coordinates preserved. DT is split by patient ($7{:}1{:}2$ train/val/test) without overlap, and \textcolor{black}{DT-selected models are applied directly to SZ and TCGA without tuning (dataset details in the Supplementary Material).}}
\begin{table}[!t]
\centering
\captionsetup{type=figure}
\includegraphics[width=\columnwidth]{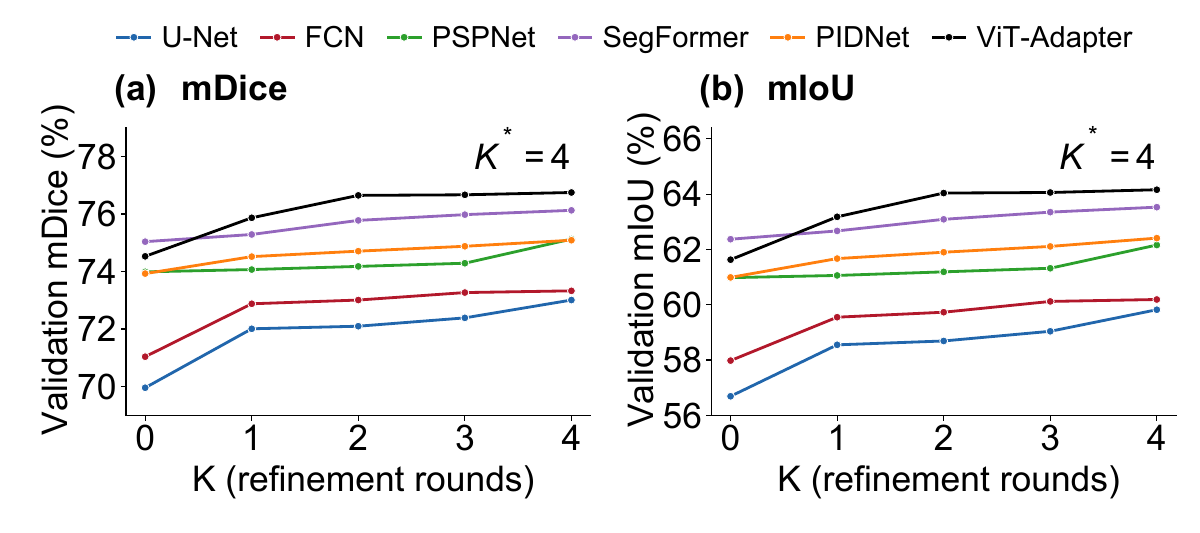}
\caption{Validation mDice (a) and mIoU (b) of Six Base Segmenters Across Refinement Rounds $K$.}
\label{fig:validation_k}
\par\vspace{\floatsep}
\captionsetup{type=table}
\caption{Segmentation Performance Across Different Base Segmenters \textcolor{black}{(\%)}. \textcolor{black}{Bold indicates the best result for each base segmenter.}}
\label{tab:base_segmenter_test}
\footnotesize
\setlength{\tabcolsep}{1.5pt}
\renewcommand{\arraystretch}{1.08}
\begin{tabular*}{\columnwidth}{@{\extracolsep{\fill}}llrrrrrr@{}}
\toprule
& & \multicolumn{2}{c}{Baseline} & \multicolumn{2}{c}{+ \textbf{Ours}} & \multicolumn{2}{c}{$\Delta$ (pp)} \\
\cmidrule(lr){3-4}\cmidrule(lr){5-6}\cmidrule(l){7-8}
Method & Backbone & mIoU & mDice & mIoU & mDice & mIoU & mDice \\
\midrule
U-Net~\modelcite{ronneberger2015unet} & U-Net-S5 & 52.73 & 66.61 & \textbf{55.10} & \textbf{69.77} & +2.37 & +3.16 \\
FCN~\modelcite{long2015fcn} & ResNet-50 & 55.42 & 69.13 & \textbf{59.96} & \textbf{73.61} & +4.54 & +4.48 \\
PSPNet~\modelcite{zhao2017pspnet} & ResNet-50 & 58.72 & 71.92 & \textbf{60.35} & \textbf{73.50} & +1.63 & +1.58 \\
SegFormer~\modelcite{xie2021segformer} & MiT-B2 & 61.25 & 74.41 & \textbf{62.72} & \textbf{75.69} & +1.47 & +1.28 \\
PIDNet~\modelcite{xu2023pidnet} & PIDNet-S & 59.42 & 73.34 & \textbf{61.87} & \textbf{75.50} & +2.45 & +2.16 \\
ViT-Adapter~\modelcite{chen2023vitadapter} & ViT (UNI2-h) & 64.36 & 76.89 & \textbf{67.05} & \textbf{79.45} & +2.69 & +2.56 \\
\bottomrule
\end{tabular*}
\end{table}

\paragraph{Implementation Details.}
\textcolor{black}{The Baseline pairs ViT-Adapter~\cite{chen2023vitadapter} (ViT backbone~\cite{dosovitskiy2021vit} with pretrained UNI2-h weights~\cite{chen2024uni,mahmoodlab2025uni2}) and a Mask2Former head~\cite{cheng2022mask2former}; refinement resizes each patch to $224\times224$ to extract $16\times16$ frozen $1536$-D UNI2-h tokens. Both \emph{merged} and \emph{separated} branches use independent weights with $d=256$, $L=8$ queries, 8 heads, 2 Transformer layers (FFN dim $1024$), $\tau=0.5$, and attention/head dropout of $0.1$/$0.2$. We train the Baseline on four 40~GB A100 GPUs and refinement modules on one A100 GPU; since both backbones remain frozen, patch predictions and visual tokens are extracted once offline and reused across epochs and stages. Refinement modules are trained via AdamW~\cite{loshchilov2019adamw} (\textcolor{black}{learning rate $10^{-4}$ and weight decay $10^{-4}$}; batch size 4 for \emph{merged}, ROI-level updates for \emph{separated}) for up to 30 epochs (patience 6), selecting checkpoints by target-class validation mDice. Validation 11-class mDice selects $K^*=4$ (fixed in ablations).}

\paragraph{\textcolor{black}{Evaluation Metrics.}}
\textcolor{black}{We report 11-class macro-averaged Dice (mDice) and \textcolor{black}{Intersection over Union (IoU; mIoU)}, including background, from each cohort's aggregated pixel confusion matrix.}

\subsection{Adaptation to Different Baseline Segmentation Models}

\textcolor{black}{\textcolor{black}{To evaluate the adaptability of HistoRefiner across different base segmenters}, we pair it with six representative segmenters independently trained on the DT training set: U-Net~\cite{ronneberger2015unet}, FCN~\cite{long2015fcn}, PSPNet~\cite{zhao2017pspnet}, SegFormer~\cite{xie2021segformer}, PIDNet~\cite{xu2023pidnet}, and ViT-Adapter~\cite{chen2023vitadapter} (initialized with pretrained UNI2-h weights~\cite{chen2024uni,mahmoodlab2025uni2}). \textcolor{black}{For each frozen model, HistoRefiner builds specific confusion groups (sequences in the Supplementary Material) and trains its refiner on shared frozen UNI2-h features.} \textcolor{black}{As shown in Figure~\figtabref{\ref{fig:validation_k}}, as the number of refinement rounds increases, validation mDice and mIoU improve progressively across all six base segmenters, with every model reaching its optimum at $K^*=4$. Although the confusion groups and refinement orders vary across different base segmenters, consecutive multi-round refinement consistently improves segmentation performance. On the DT test set (Table~\figtabref{\ref{tab:base_segmenter_test}}), HistoRefiner improves mIoU by 1.47--4.54 percentage points \textcolor{black}{(pp)} and mDice by 1.28--4.48\textcolor{black}{~pp} across the six models. Even on ViT-Adapter, which uses the same pretrained UNI2-h backbone, HistoRefiner yields gains of 2.69 and 2.56\textcolor{black}{~pp} to reach the highest overall accuracy (67.05\% mIoU and 79.45\% mDice), and we adopt ViT-Adapter as the default Baseline below.}}

\begin{figure}[!t]
\centering
\includegraphics[width=\columnwidth,trim=2.50bp 2.42bp 0bp 2.50bp,clip]{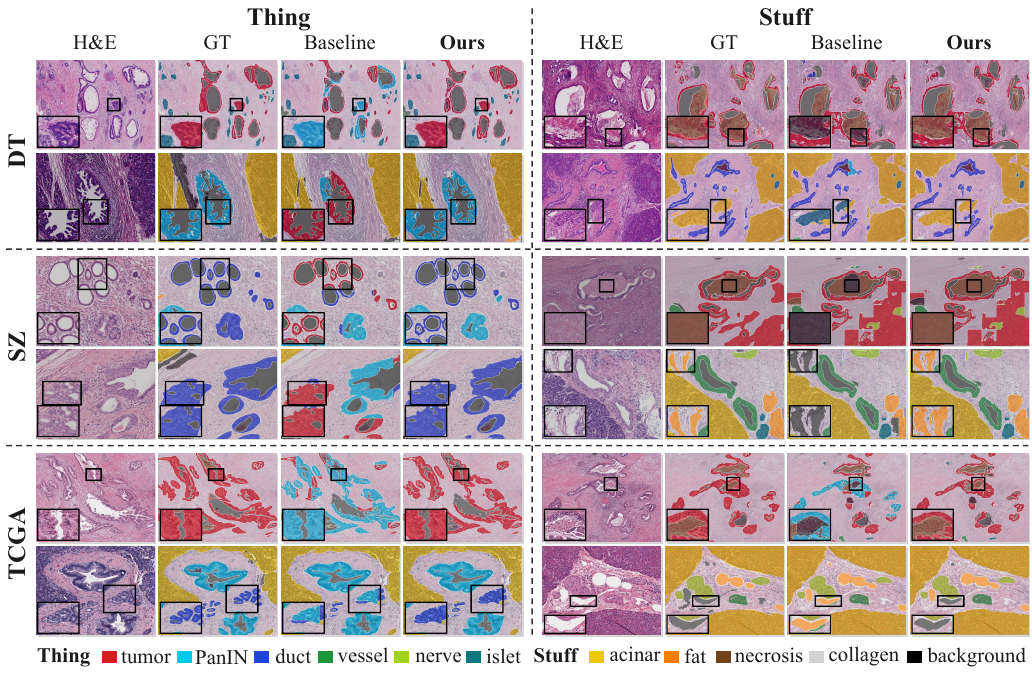}
\caption{Visualization of Segmentation Results on DT, SZ, and TCGA. GT denotes ground truth, and different colors represent different tissue classes.}
\label{fig:qualitative_main}
\end{figure}

\subsection{Comparison with State-of-the-Art Methods}
\label{sec:comparison}

\begin{table}[!htb]
\centering
\caption{\textcolor{black}{Performance Comparison with Pathology Segmentation and Post-Hoc Refinement Methods on DT, SZ, and TCGA \textcolor{black}{(\%)}. Baseline denotes ViT-Adapter~\modelcite{chen2023vitadapter} initialized with the same pretrained UNI2-h weights~\modelcite{chen2024uni,mahmoodlab2025uni2} used by HistoRefiner. \textcolor{black}{Bold and underlining indicate the best and second-best results in each column, respectively.}}}
\label{tab:refinement_comparison}
\footnotesize
\setlength{\tabcolsep}{1.2pt}
\color{black}
\begin{tabular*}{\columnwidth}{@{\extracolsep{\fill}}lrrrrrr@{}}
\toprule
& \multicolumn{2}{c}{DT}
  & \multicolumn{2}{c}{SZ}
  & \multicolumn{2}{c}{TCGA} \\
\cmidrule(lr){2-3}
\cmidrule(lr){4-5}
\cmidrule(lr){6-7}
Method
& mIoU & mDice
& mIoU & mDice
& mIoU & mDice \\
\midrule
\multicolumn{7}{l}{\textit{Multi-resolution pathology segmentation}} \\
HookNet\textcolor{black}{$^{\dagger}$}~\modelcite{vanrijthoven2021hooknet}
& 51.78 & 65.75 & 34.49 & 47.08 & 30.09 & 41.14 \\
MFTrans\textcolor{black}{$^{\dagger}$}~\modelcite{yang2025mftrans}
& 24.41 & 34.28 & 16.99 & 25.79 & 19.25 & 26.47 \\

\midrule
\multicolumn{7}{l}{\textit{Pathology foundation segmentation}} \\
\textcolor{black}{PathSegmentor}\textcolor{black}{$^{\dagger}$}~\modelcite{chen2026pathsegmentor}
& \textcolor{black}{60.18} & \textcolor{black}{73.09} & \textcolor{black}{38.61} & \textcolor{black}{50.85} & \textcolor{black}{43.15} & \textcolor{black}{57.04} \\
\textcolor{black}{BiomedParse}\textcolor{black}{$^{\dagger}$}~\modelcite{zhao2025biomedparse}
& \textcolor{black}{57.73} & \textcolor{black}{70.99} & \textcolor{black}{53.05} & \textcolor{black}{66.49} & \textcolor{black}{48.64} & \textcolor{black}{62.43} \\
Baseline\textcolor{black}{$^{\dagger}$}
& 64.36 & 76.89 & 64.36 & 77.05 & 60.58 & 73.60 \\

\midrule
\multicolumn{7}{l}{\textit{Generic segmentation refinement (on Baseline)}} \\
+ Unit Majority Vote
& 64.18 & 76.69 & 65.27 & 77.91 & 60.80 & 73.84 \\
+ Unit Prob. Vote
& 64.61 & 77.12 & \underline{65.56} & \underline{78.20} & 60.80 & 73.84 \\
+ DenseCRF~\modelcite{krahenbuhl2011densecrf}
& 64.88 & 77.28 & 64.54 & 77.18 & \underline{61.12} & \underline{74.00} \\
+ PPAC\textcolor{black}{$^{\dagger}$}~\modelcite{wannenwetsch2020ppac}
& 64.65 & 77.17 & 64.32 & 77.01 & 60.78 & 73.78 \\
+ CascadePSP\textcolor{black}{$^{\ast}$}~\modelcite{cheng2020cascadepsp}
& \underline{64.92} & 77.25 & 64.66 & 77.24 & 60.63 & 73.59 \\
+ SegFix\textcolor{black}{$^{\dagger}$}~\modelcite{yuan2020segfix}
& 64.44 & 76.95 & 64.44 & 77.10 & 60.66 & 73.66 \\
+ SegRefiner-HR\textcolor{black}{$^{\ast}$}~\modelcite{wang2023segrefiner}
& 63.40 & 76.25 & 63.99 & 76.75 & 60.01 & 73.18 \\

\midrule
\multicolumn{7}{l}{\textit{Foundation-model refinement (on Baseline)}} \\
+ SAMRefiner\textcolor{black}{$^{\ast}$}~\modelcite{lin2025samrefiner}
& 61.36 & 74.29 & 58.91 & 71.99 & 56.61 & 69.96 \\
+ PromptMoE\textcolor{black}{$^{\ast}$}~\modelcite{price2026promptmoe}
& 62.12 & 74.79 & 58.78 & 72.32 & 59.02 & 72.09 \\

\midrule
\multicolumn{7}{l}{\textit{Structure--environment refinement (Ours)}} \\
\textcolor{black}{PathSegmentor + \textbf{Ours}}\textcolor{black}{$^{\dagger}$}
& \textcolor{black}{64.82} & \textcolor{black}{77.41} & \textcolor{black}{46.31} & \textcolor{black}{60.59} & \textcolor{black}{51.53} & \textcolor{black}{66.45} \\
\textcolor{black}{BiomedParse + \textbf{Ours}}\textcolor{black}{$^{\dagger}$}
& \textcolor{black}{64.43} & \textcolor{black}{\underline{77.49}} & \textcolor{black}{60.29} & \textcolor{black}{74.13} & \textcolor{black}{54.30} & \textcolor{black}{68.60} \\
\textcolor{black}{Baseline + \textbf{Ours}}\textcolor{black}{$^{\dagger}$}
& \textbf{67.05} & \textbf{79.45}
& \textbf{68.20} & \textbf{80.48}
& \textbf{65.06} & \textbf{78.05} \\
\bottomrule
\end{tabular*}
\par\smallskip
\raggedright\scriptsize
\textcolor{black}{$^{\dagger}$Trained or fine-tuned on the DT training set;\quad $^{\ast}$Evaluated using official pretrained weights without DT training (voting and DenseCRF are training-free).}
\color{black}
\end{table}

\textcolor{black}{We compare HistoRefiner across DT, SZ, and TCGA (Table~\figtabref{\ref{tab:refinement_comparison}}) with: (1) multi-resolution pathology segmenters trained from scratch on DT, HookNet~\cite{vanrijthoven2021hooknet} and MFTrans~\cite{yang2025mftrans}; (2) DT-trained pathology foundation segmenters, including text-prompted PathSegmentor~\cite{chen2026pathsegmentor} and BiomedParse~\cite{zhao2025biomedparse} as well as our Baseline (ViT-Adapter~\cite{chen2023vitadapter} with pretrained UNI2-h weights~\cite{chen2024uni,mahmoodlab2025uni2}); and (3) post-hoc refiners on frozen Baseline predictions, spanning training-free unit voting and DenseCRF~\cite{krahenbuhl2011densecrf}, DT-trained task-specific refiners (PPAC~\cite{wannenwetsch2020ppac} and SegFix~\cite{yuan2020segfix}), and universal refiners evaluated with their official task-agnostic pretrained weights following their intended zero-shot usage (CascadePSP~\cite{cheng2020cascadepsp}, SegRefiner-HR~\cite{wang2023segrefiner}, SAMRefiner~\cite{lin2025samrefiner}, and PromptMoE~\cite{price2026promptmoe})\textcolor{black}{, with comparison setups in the Supplementary Material}.}

\begin{table}[!htb]
\centering
\caption{Per-Class Dice Comparison \textcolor{black}{(\%)} for Representative Tissue Classes. \textcolor{black}{Parentheses in bold show Dice gains (pp) over the Baseline.}}
\label{tab:thing_dice}
\footnotesize
\setlength{\tabcolsep}{3pt}
\renewcommand{\arraystretch}{1.15}
\begin{tabular*}{\columnwidth}{@{\extracolsep{\fill}}lcccc@{}}
\toprule
Dataset & Tumor & PanIN & Duct & \textcolor{black}{3-Class} mDice \\
\midrule
DT & \shortstack{72.18\\[1pt]{\scriptsize \textbf{(+3.55)}}} & \shortstack{63.86\\[1pt]{\scriptsize \textbf{(+14.55)}}} & \shortstack{64.57\\[1pt]{\scriptsize \textbf{(+7.32)}}} & \shortstack{66.87\\[1pt]{\scriptsize \textbf{(+8.48)}}} \\
\addlinespace[3pt]
SZ & \shortstack{67.57\\[1pt]{\scriptsize \textbf{(+3.04)}}} & \shortstack{78.09\\[1pt]{\scriptsize \textbf{(+20.12)}}} & \shortstack{64.81\\[1pt]{\scriptsize \textbf{(+11.67)}}} & \shortstack{70.16\\[1pt]{\scriptsize \textbf{(+11.61)}}} \\
\addlinespace[3pt]
TCGA & \shortstack{73.56\\[1pt]{\scriptsize \textbf{(+9.81)}}} & \shortstack{69.81\\[1pt]{\scriptsize \textbf{(+33.94)}}} & \shortstack{55.99\\[1pt]{\scriptsize \textbf{(+1.92)}}} & \shortstack{66.45\\[1pt]{\scriptsize \textbf{(+15.22)}}} \\
\bottomrule
\end{tabular*}
\end{table}

\textcolor{black}{In Table~\figtabref{\ref{tab:refinement_comparison}}, HistoRefiner with the Baseline outperforms DT-trained multi-resolution networks (HookNet and MFTrans) and fine-tuned foundation segmenters (PathSegmentor and BiomedParse), reaching 79.45\%, 80.48\%, and 78.05\% mDice on DT, SZ, and TCGA (+2.56, +3.43, and +4.45~pp over the Baseline). Further applying HistoRefiner to PathSegmentor boosts mDice by 4.32, 9.74, and 9.41~pp across DT, SZ, and TCGA, while BiomedParse gains 6.50, 7.64, and 6.17~pp; pairing with the UNI2-h Baseline avoids extra backbone overhead via the shared frozen encoder. On the frozen Baseline, competing post-hoc refiners reach at most 77.28\%, 78.20\%, and 74.00\% mDice, which HistoRefiner surpasses by 2.17, 2.28, and 4.05~pp. These methods mainly perform intra-unit label or probability voting, pixel- or boundary-level filtering, or class-agnostic single-mask refinement via diffusion or SAM prompting, whereas HistoRefiner reclassifies cross-patch units by jointly modeling multi-class tissue semantics and microenvironment context. Furthermore, overlapping sliding-window inference (stride 256) lifts Baseline mDice by 1.82, 1.03, and 1.45~pp yet trails non-overlapping HistoRefiner (by 0.74, 2.40, and 3.00~pp), while refining overlapping predictions adds 2.13, 2.76, and 4.27~pp (sliding-window results in the Supplementary Material). At the class level, since baseline errors concentrate among morphologically similar ductal epithelial classes (tumor, PanIN, and duct), Round 1 prioritizes this group and boosts 3-class mDice by 8.48, 11.61, and 15.22~pp (Table~\figtabref{\ref{tab:thing_dice}}). Simultaneous gains across tumor, PanIN, and duct show that cross-patch merging in the \emph{merged} branch improves discrimination among all three lesions rather than biasing toward a dominant class. Rounds 2--4 refine remaining confusions (e.g., +1.68--2.62~pp necrosis Dice; per-class results in the Supplementary Material). Figure~\figtabref{\ref{fig:qualitative_main}} (more visualizations in the Supplementary Material) illustrates how HistoRefiner resolves cross-patch inconsistencies and region-level tissue confusion.}

\paragraph{\textcolor{black}{Cross-Organ Applicability on Breast Cancer.}}
\textcolor{black}{To extend HistoRefiner's structure--environment refinement to other organs and tissue taxonomies, we select the \emph{tissue-bcss} subset of the public TIGER breast cancer benchmark~\cite{rijthoven2026analysis,amgad2019structured}. \textcolor{black}{We split the 151 ROIs into training, validation, and test sets (76/30/45).} \textcolor{black}{We evaluate six target tissue classes: invasive tumor (Tumor), tumor-associated stroma (T-Stroma), in-situ tumor (In-Situ), healthy glands (Glands), necrosis not in-situ (Necr.), and inflamed stroma (I-Stroma)}. We incorporate lightweight adaptations to address the benchmark's severe class imbalance \textcolor{black}{(TIGER setup and results in the Supplementary Material)}. As shown in Table~\figtabref{\ref{tab:tiger_breast}}, HistoRefiner improves 6-class mDice by \textcolor{black}{2.94~pp} (61.59\% to 64.53\%, +2.05\textcolor{black}{~pp} in mIoU), including gains of \textcolor{black}{14.61 and 3.20~pp} on healthy glands and \textcolor{black}{in-situ tumor}.}

\begingroup
\setlength{\intextsep}{6pt plus 1pt minus 1pt}
\begin{table}[!htb]
\centering
\caption{\textcolor{black}{Cross-Organ Applicability Across Six Tissue Classes on the TIGER Breast Cancer Benchmark~\modelcite{rijthoven2026analysis} (Test Set Dice and Overall Metrics, \%). \textcolor{black}{Bold indicates the best result in each column.}}}
\label{tab:tiger_breast}
\fontsize{7.2}{8.8}\selectfont
\setlength{\tabcolsep}{1.4pt}
\renewcommand{\arraystretch}{1.12}
\color{black}
\begin{tabular*}{\columnwidth}{@{\extracolsep{\fill}}lcccccccc@{}}
\toprule
& \multicolumn{6}{c}{Per-class Dice} & \multicolumn{2}{c}{Overall} \\
\cmidrule(lr){2-7}\cmidrule(lr){8-9}
Method & Tumor & T-Stroma & \textcolor{black}{In-Situ} & Glands & Necr. & I-Stroma & mIoU & mDice \\
\midrule
Baseline & 80.77 & \textbf{78.78} & 32.49 & 23.03 & \textbf{78.32} & 76.14 & 48.50 & 61.59 \\
\textcolor{black}{+ \textbf{Ours}} & \textbf{80.84} & 78.75 & \textbf{35.69} & \textbf{37.64} & 78.05 & \textbf{76.25} & \textbf{50.55} & \textbf{64.53} \\
\bottomrule
\end{tabular*}
\color{black}
\end{table}
\endgroup

\subsection{\textcolor{black}{Ablation and Efficiency Analysis}}
\label{sec:ablations}

\begingroup
\setlength{\intextsep}{6pt plus 1pt minus 1pt}
\begin{table}[!htb]
\centering
\caption{\textcolor{black}{Ablation Study of Core Components in HistoRefiner on DT, SZ, and TCGA \textcolor{black}{(\%)}. \textcolor{black}{Bold indicates the best result in each column.}}}
\label{tab:ablation_test}
\fontsize{7.5}{9}\selectfont
\setlength{\tabcolsep}{0.8pt}
\renewcommand{\arraystretch}{1.10}
\color{black}
\begin{tabular*}{\columnwidth}{@{\extracolsep{\fill}}lcccccccrrrrrr@{}}
\toprule
& \multicolumn{7}{c}{Components} & \multicolumn{2}{c}{DT} & \multicolumn{2}{c}{SZ} & \multicolumn{2}{c}{TCGA} \\
\cmidrule(lr){2-8}\cmidrule(lr){9-10}\cmidrule(lr){11-12}\cmidrule(l){13-14}
Variant & A & B & M & S & E & G & L & \textcolor{black}{mIoU} & \textcolor{black}{mDice} & \textcolor{black}{mIoU} & \textcolor{black}{mDice} & \textcolor{black}{mIoU} & \textcolor{black}{mDice} \\
\midrule
Baseline & & & & & & & & \textcolor{black}{64.36} & \textcolor{black}{76.89} & \textcolor{black}{64.36} & \textcolor{black}{77.05} & \textcolor{black}{60.58} & \textcolor{black}{73.60} \\
\midrule
All-in-one & & & & $\checkmark$ & $\checkmark$ & $\checkmark$ & $\checkmark$ & \textcolor{black}{65.71} & \textcolor{black}{78.07} & \textcolor{black}{65.87} & \textcolor{black}{78.42} & \textcolor{black}{61.90} & \textcolor{black}{75.24} \\
Confusion-only & & $\checkmark$ & & $\checkmark$ & $\checkmark$ & $\checkmark$ & $\checkmark$ & \textcolor{black}{64.25} & \textcolor{black}{76.73} & \textcolor{black}{65.64} & \textcolor{black}{78.14} & \textcolor{black}{60.79} & \textcolor{black}{73.97} \\
All-Separated & $\checkmark$ & $\checkmark$ & & $\checkmark$ & $\checkmark$ & $\checkmark$ & $\checkmark$ & \textcolor{black}{67.45} & \textcolor{black}{79.78} & \textcolor{black}{66.46} & \textcolor{black}{78.99} & \textcolor{black}{62.55} & \textcolor{black}{75.50} \\
All-Merged & $\checkmark$ & $\checkmark$ & $\checkmark$ & & $\checkmark$ & $\checkmark$ & $\checkmark$ & \textcolor{black}{51.39} & \textcolor{black}{64.63} & \textcolor{black}{54.00} & \textcolor{black}{66.42} & \textcolor{black}{50.18} & \textcolor{black}{62.48} \\
Self-only & $\checkmark$ & $\checkmark$ & $\checkmark$ & $\checkmark$ & & & $\checkmark$ & \textcolor{black}{67.19} & \textcolor{black}{79.57} & \textcolor{black}{64.21} & \textcolor{black}{76.84} & \textcolor{black}{61.75} & \textcolor{black}{74.95} \\
w/o Gating & $\checkmark$ & $\checkmark$ & $\checkmark$ & $\checkmark$ & $\checkmark$ & & $\checkmark$ & \textcolor{black}{\textbf{68.19}} & \textcolor{black}{\textbf{80.44}} & \textcolor{black}{67.77} & \textcolor{black}{80.14} & \textcolor{black}{63.53} & \textcolor{black}{76.70} \\
w/o Soft label & $\checkmark$ & $\checkmark$ & $\checkmark$ & $\checkmark$ & $\checkmark$ & $\checkmark$ & & \textcolor{black}{67.22} & \textcolor{black}{79.53} & \textcolor{black}{66.92} & \textcolor{black}{79.21} & \textcolor{black}{64.81} & \textcolor{black}{77.79} \\
\midrule
\textbf{Full} & $\checkmark$ & $\checkmark$ & $\checkmark$ & $\checkmark$ & $\checkmark$ & $\checkmark$ & $\checkmark$ & \textcolor{black}{67.05} & \textcolor{black}{79.45} & \textcolor{black}{\textbf{68.20}} & \textcolor{black}{\textbf{80.48}} & \textcolor{black}{\textbf{65.06}} & \textcolor{black}{\textbf{78.05}} \\
\bottomrule
\end{tabular*}
\par\smallskip
\raggedright\scriptsize
\textbf{A}: visual affinity $S_{ab}$;\quad
\textbf{B}: bidirectional confusion $E_{ab}$;\quad
\textbf{M}: merged unit construction;\quad
\textbf{S}: separated unit construction;\quad
\textbf{E}: multi-scale environmental memory;\quad
\textbf{G}: gated residual fusion;\quad
\textbf{L}: soft-label supervision.
\par\textcolor{black}{All-in-one uses $K=1$, Confusion-only uses $K=2$, and other refinement variants use $K=4$.}
\color{black}
\end{table}
\endgroup

\textcolor{black}{Table~\figtabref{\ref{tab:ablation_test}} evaluates the core components of HistoRefiner across DT, SZ, and TCGA. Applying the \emph{merged} branch to all groups (All-Merged\textcolor{black}{, Eq.~\figtabref{\eqref{eq:units}}}) sums probabilities across \emph{stuff}-involved groups and disrupts tissue boundaries, reducing mDice by 14.82, 14.06, and 15.57\textcolor{black}{~pp} on DT, SZ, and TCGA. \textcolor{black}{Conversely, applying the \emph{separated} branch to all groups (All-Separated) avoids over-merging and slightly exceeds Full on internal DT (79.78\% vs.\ 79.45\%), but cannot merge parts of the same structure assigned to different classes in \emph{thing}-only groups, trailing Full by 1.49 and 2.55~pp on external SZ and TCGA, respectively.} Removing environmental reasoning (Self-only) performs comparably on in-domain DT (79.57\%) but drops by 3.64 and 3.10\textcolor{black}{~pp} on SZ and TCGA under cross-center shifts. Merging all classes into one group (All-in-one) or grouping only by bidirectional confusion $E_{ab}$ without visual affinity $S_{ab}$ (Confusion-only\textcolor{black}{, Eq.~\figtabref{\eqref{eq:group_priority}}}) collapses the partition into mixed \emph{separated}-routed groups, degrading mDice to \textcolor{black}{73.97\%--78.42\%}. Because $S_{ab}$ depends solely on ground-truth UNI2-h prototypes, $S_{ab}$ alone enforces an identical static partition across all segmenters; multiplying by $E_{ab}$ adapts group composition and order to each backbone's error modes. \textcolor{black}{With architecture fixed and only checkpoints and $K^*$ selected on DT validation, while omitting context, gating, or soft labels slightly raises in-center DT mDice (+0.08--0.99~pp) via staining shortcuts,} \textcolor{black}{these ablated variants exhibit weaker generalization on the external SZ and TCGA cohorts: removing cross-patch merging (All-Separated), environmental context (Self-only\textcolor{black}{, Eq.~\figtabref{\eqref{eq:context_retrieval}}}), gating \textcolor{black}{(Eq.~\figtabref{\eqref{eq:gated_residual}})}, or soft-label supervision \textcolor{black}{(Eq.~\figtabref{\eqref{eq:loss}})} reduces external mDice by up to 2.55, 3.64, 1.35, and 1.27~pp, respectively, demonstrating that the complete design is essential for robust cross-cohort generalization.} Moreover, direct per-token classifiers (linear probe, MLP, and $k$NN) on the same frozen UNI2-h features reach at most 75.23\% mDice on DT (vs.\ 79.45\% for Ours; \textcolor{black}{classifier details in the Supplementary Material}), confirming that strong foundation features alone cannot substitute for structure-level refinement.}

\paragraph{\textcolor{black}{Computational Efficiency.}}
\textcolor{black}{Across all four stages, HistoRefiner adds 12.75M trainable parameters (93.3~min cumulative training and validation on one A100 GPU); given cached base predictions and UNI2-h tokens, four-round refinement takes 13.60~s on a 23.29~MP DT ROI (104 patches; \textcolor{black}{parameter and runtime details in the Supplementary Material}).}

\section{\textcolor{black}{Discussion}}
\label{sec:discussion}

\textcolor{black}{\textcolor{black}{While HistoRefiner consistently improves diverse base segmenters across cohorts without retraining, several limitations remain.} First, \textcolor{black}{although} our unit construction and reasoning modules generalize across taxonomies given a one-time task-level $\mathcal{C}_{\mathrm{thing}}/\mathcal{C}_{\mathrm{stuff}}$ specification, automating this topological assignment and extending validation to broader organs and staining protocols remain important future directions. Second, although HistoRefiner already handles large megapixel ROIs (up to 78.36~MP), environmental memory currently operates at the ROI level without explicit unit-to-grid coordinates; acquiring WSI-level annotations to explore unit-centric local retrieval on full gigapixel slides \textcolor{black}{deserves} further study. Finally, while our method focuses on structure-level semantic correction, incorporating pixel-level boundary refinement could further improve segmentation performance.}

\section{Conclusion}
\label{sec:conclusion}

\textcolor{black}{In this work, we \textcolor{black}{present} HistoRefiner, a segmenter-agnostic post-hoc framework for structure-level semantic refinement that resolves local class confusion and cross-patch inconsistencies in histopathology segmentation. HistoRefiner identifies priority-ordered confusion groups, constructs topology-aware cross-patch \emph{merged} and \emph{separated} structural units, and refines unit predictions by combining intrinsic structural features with multi-scale environmental context. Experiments demonstrate consistent gains across diverse base segmenters, strong cross-cohort generalization across pancreatic cancer cohorts, and cross-organ applicability on the public TIGER breast cancer benchmark.}

\clearpage
\appendix
\setcounter{section}{0}
\setcounter{figure}{0}
\setcounter{table}{0}
\setcounter{equation}{0}
\renewcommand{\thesection}{\Alph{section}}
\renewcommand{\thefigure}{\Roman{figure}}
\renewcommand{\thetable}{\Roman{table}}
\renewcommand{\theequation}{\Roman{equation}}
\renewcommand{\theHsection}{supp.\Alph{section}}
\renewcommand{\theHfigure}{supp.\Roman{figure}}
\renewcommand{\theHtable}{supp.\Roman{table}}
\renewcommand{\theHequation}{supp.\Roman{equation}}
\maketitlesupplementary
\raggedbottom

\section*{Contents}
\vspace{0.5em}
\begin{itemize}[leftmargin=1.8em,itemsep=2pt]
  \item[\textbf{\ref*{sec:supp_method_details}}] \hyperref[sec:supp_method_details]{Implementation Details of Method Components}
  \item[\textbf{\ref*{sec:roi_dimensions}}] \hyperref[sec:roi_dimensions]{Pancreatic Dataset Overview}
  \item[\textbf{\ref*{sec:supp_efficiency}}] \hyperref[sec:supp_efficiency]{Computational Efficiency and Parameter Analysis}
  \item[\textbf{\ref*{sec:supp_base_groups}}] \hyperref[sec:supp_base_groups]{Refinement Sequences Across Base Segmenters}
  \item[\textbf{\ref*{sec:supp_adaptation}}] \hyperref[sec:supp_adaptation]{Adaptation Protocols for Comparison Methods}
  \item[\textbf{\ref*{sec:supp_perclass}}] \hyperref[sec:supp_perclass]{Complete Segmentation Results for Each Tissue Class}
  \item[\textbf{\ref*{sec:supp_qualitative}}] \hyperref[sec:supp_qualitative]{Additional Qualitative Visualizations}
  \item[\textbf{\ref*{sec:supp_overlap}}] \hyperref[sec:supp_overlap]{Comparison with Overlapping Sliding-Window Inference}
  \item[\textbf{\ref*{sec:supp_tiger}}] \hyperref[sec:supp_tiger]{Cross-Organ Applicability on the TIGER Breast Cancer Benchmark}
  \item[\textbf{\ref*{sec:supp_uni_baselines}}] \hyperref[sec:supp_uni_baselines]{Comparison with Direct Classifiers on Frozen UNI2-h Features}
\end{itemize}
\vspace{0.5em}

\section{\textcolor{black}{Implementation Details of Method Components}}
\label{sec:supp_method_details}
\color{black}

\paragraph{\textcolor{black}{Multi-prototype construction.}}
\textcolor{black}{To construct the training prototypes in Section~\figtabref{\ref*{sec:grouping}}, we retain pure UNI2-h tokens ($\mathbf{x}_t\in\mathbb{R}^{1536}$, $32\times32$ pixels) from the DT training set whose majority ground-truth class covers $\ge 90\%$ of valid pixels. After patient-balanced sampling, these tokens undergo $\ell_2$-normalization, shared $128$-D PCA, and re-normalization. For each class, we run MiniBatch K-Means across candidate prototype counts $M_a\in\{2,\dots,6\}$ with five fixed random seeds, computing stability and silhouette score on a fixed evaluation subset of at most $2{,}500$ tokens. Retaining only candidates with mean pairwise Adjusted Rand Index ($\mathrm{ARI}\ge 0.70$) and at least $100$ tokens per cluster across all five runs, we select the eligible $M_a$ with the highest mean silhouette score and adopt the cluster centers from its highest-silhouette run (or set $M_a=1$ if no candidate qualifies). This yields $18$ prototypes ($M_a=3$: background, vessel; $M_a=2$: nerve, islet, collagen; $M_a=1$: remaining six classes). Assigning each pure class-$a$ token in this $128$-D space to its closest $\ell_2$-normalized prototype in $\{\boldsymbol{\mu}_{a,m}\}_{m=1}^{M_a}$ by cosine similarity, $\pi_{a,m}$ in Eq.~\figtabref{(\ref*{eq:affinity})} is averaged equally across patients via Eq.~\figtabref{\eqref{eq:supp_pi}}:}
\begin{equation}
\pi_{a,m}
=
\frac{1}{|\mathcal{P}_a|}
\sum_{p\in\mathcal{P}_a}
\frac{n_{p,a,m}}{n_{p,a}},
\label{eq:supp_pi}
\end{equation}
\textcolor{black}{where $\mathcal{P}_a$ denotes training patients containing pure class-$a$ tokens, and $n_{p,a,m}$ ($n_{p,a}=\sum_m n_{p,a,m}$) counts patient $p$'s tokens assigned to prototype $m$.}

\paragraph{Log-coverage attention and environmental memory pooling.}
\textcolor{black}{Section~\figtabref{\ref*{sec:reasoning}} uses two coverage-weighted formulations:}

(1) \emph{Structural coverage bias.} \textcolor{black}{Because $\mathcal{T}_u$ retains only overlapping tokens ($r_{u,t}>0$), $\log r_{u,t}$ is well-defined and added to the pre-softmax logits of every attention head $h\in\{1,\dots,H\}$ and learnable query $i\in\{1,\dots,L\}$ in Eq.~\figtabref{(\ref*{eq:self_encoding})} as in Eq.~\figtabref{\eqref{eq:supp_cov_attn}}:}
\begin{equation}
\thinmuskip=1mu\medmuskip=2mu\thickmuskip=3mu
\color{black}
\begin{aligned}
\alpha_{u,i,t}^{(h)}
&=
\frac{
\exp\!\left(
\mathbf{q}_{i,h}^\top\mathbf{k}_{t,h}/\sqrt{d_h}
+\log r_{u,t}
\right)}
{
\sum_{s\in\mathcal{T}_u}
\exp\!\left(
\mathbf{q}_{i,h}^\top\mathbf{k}_{s,h}/\sqrt{d_h}
+\log r_{u,s}
\right)
},\\
\mathbf{e}_{u,i}
&=\mathbf{W}_O\,\operatorname{Concat}_{h=1}^{H}\!\left(\sum_{t\in\mathcal{T}_u}\alpha_{u,i,t}^{(h)}\tilde{\mathbf{v}}_{t,h}\right),
\end{aligned}
\label{eq:supp_cov_attn}
\end{equation}
\textcolor{black}{where $H=8$, $d_h=d/H=32$ ($d=256$), $\mathbf{q}_{i,h}$, $\mathbf{k}_{t,h}$, and $\tilde{\mathbf{v}}_{t,h}\in\mathbb{R}^{d_h}$ are the head-$h$ query, key, and value vectors, $\mathbf{W}_O\in\mathbb{R}^{d\times d}$ is the output projection, and stacking $\{\mathbf{e}_{u,i}\}_{i=1}^{L}$ yields $\mathbf{E}_u\in\mathbb{R}^{L\times d}$.}

(2) \emph{Environmental memory pooling.} \textcolor{black}{For each spatial bin $b$ ($1\times1$, $2\times2$, $4\times4$) and class $c$, tokens centered in $b$ ($\chi_b(t)=1$) are weighted-pooled by valid environmental pixel counts $n_{u,t,c}$ (outside $G_k$ for \emph{merged}; outside $\Omega_u$ in $Y^{(k-1)}$ for \emph{separated}) via Eq.~\figtabref{\eqref{eq:supp_env_pool}}:}
\begin{equation}
\mathbf{v}_{u,b,c}
=
\frac{
\sum_t \chi_b(t)\,n_{u,t,c}\,\mathbf{x}_t
}{
\sum_t \chi_b(t)\,n_{u,t,c}
},
\label{eq:supp_env_pool}
\end{equation}
\textcolor{black}{together with a global cross-class item pooled over $\sum_c n_{u,t,c}$ \textcolor{black}{(assigned dedicated global class and scale indices $c_{\mathrm{glob}}$ and $s_{\mathrm{glob}}$ in $\operatorname{Emb}_{\mathrm{cls}}$ and $\operatorname{Emb}_{\mathrm{scale}}$)}, forming $\{\mathbf{v}_j\}$ in Eq.~\figtabref{(\ref*{eq:context_retrieval})} with $j=(b,c)$. Empty entries are omitted ($\mathbf{c}_u=\mathbf{0}$ if $\mathbf{M}_u=\varnothing$).}

\section{\textcolor{black}{Pancreatic Dataset Overview}}
\label{sec:roi_dimensions}
\color{black}

Table~\figtabref{\ref{tab:dataset_composition}} details the patient, ROI, and $512\times512$ patch counts across splits for the internal DT cohort ($7{:}1{:}2$ patient-level split) and the external SZ and TCGA-PAAD test cohorts. Table~\figtabref{\ref{tab:roi_dimensions}} summarizes the ROI dimensions across all 596 ROIs in DT (training, validation, and test splits) and the 150 and 230 external test ROIs in SZ and TCGA, where area is measured as $WH/10^6$ megapixels (MP).

\begin{table}[!htb]
\centering
\caption{\textcolor{black}{Pancreatic Dataset Overview.}}
\label{tab:dataset_composition}
\footnotesize
\setlength{\tabcolsep}{3pt}
\renewcommand{\arraystretch}{1.12}
\color{black}
\begin{tabular*}{\columnwidth}{@{\extracolsep{\fill}}llrrr@{}}
\toprule
Dataset & Split / use & Patients & ROIs & Patches \\
\midrule
DT & Training & 100 & 416 & 17,837 \\
DT & Validation & 14 & 58 & 2,004 \\
DT & Test & 29 & 122 & 5,628 \\
DT & Total & 143 & 596 & 25,469 \\
\midrule
SZ & External test & 56 & 150 & 8,201 \\
TCGA & External test & 84 & 230 & 6,535 \\
\bottomrule
\end{tabular*}
\end{table}

\begin{table}[!htb]
\centering
\caption{\textcolor{black}{ROI Dimensions. Largest-ROI dimensions correspond to the maximum-area ROI.}}
\label{tab:roi_dimensions}
\footnotesize
\setlength{\tabcolsep}{2.5pt}
\renewcommand{\arraystretch}{1.12}
\color{black}
\begin{tabular*}{\columnwidth}{@{\extracolsep{\fill}}lrrr@{}}
\toprule
Cohort & DT & SZ & TCGA \\
\midrule
\textcolor{black}{ROIs (count)} & 596 & 150 & 230 \\
\textcolor{black}{Mean area (MP)} & 9.69 & 12.64 & 6.23 \\
\textcolor{black}{Largest ROI (px)} & $9649\times6460$ & $8319\times9419$ & $6807\times5562$ \\
\bottomrule
\end{tabular*}
\end{table}

\section{\textcolor{black}{Computational Efficiency and Parameter Analysis}}
\label{sec:supp_efficiency}
\color{black}

\textcolor{black}{We evaluate parameter count and runtime on a single NVIDIA A100 (40~GB) GPU. Across all four refinement stages, HistoRefiner introduces 12.75M trainable parameters in total. Given base predictions and frozen UNI2-h tokens extracted once offline, cumulative training and validation takes 93.28~min (12.32, 13.53, 5.47, and 61.96~min for Rounds~1--4, respectively); Round~4 accounts for the largest share because vessel, nerve, and collagen components produce more candidate units per ROI under ROI-level updates.}

\textcolor{black}{Table~\figtabref{\ref{tab:supp_runtime}} reports four-round refinement runtime---covering unit construction, context pooling, network inference, and label write-back from cached base predictions and UNI2-h tokens---across nine representative small, medium, and large test ROIs from DT, SZ, and TCGA (0.31--78.36~MP). Refinement takes 13.60~s on the 23.29~MP DT ROI (104 patches) and 49.68~s on the largest 78.36~MP ROI (323 patches), remaining steady at 0.11--0.16~s/patch. With the UNI2-h Baseline, visual tokens share the same frozen UNI2-h encoder without introducing an additional foundation backbone; for other base segmenters, one-time frozen UNI2-h extraction adds $\approx0.03$~s per $224\times224$ patch (10.74~s on the largest ROI).}

\begin{table}[!htb]
\centering
\caption{\textcolor{black}{Four-Round Refinement Runtime (Given Cached Base Predictions and UNI2-h Tokens) Across Representative ROI Scales.}}
\label{tab:supp_runtime}
\footnotesize
\setlength{\tabcolsep}{2.5pt}
\renewcommand{\arraystretch}{1.15}
\color{black}
\begin{tabular*}{\columnwidth}{@{\extracolsep{\fill}}lrrrr@{}}
\toprule
\shortstack{Cohort \&\\Scale} & ROI Area & Patches & \shortstack{4-Round\\Refine Time} & \shortstack{Time /\\Patch} \\
\midrule
DT Small & 0.98 MP & 6 & 0.75 s & 0.13 s \\
DT Medium & 6.50 MP & 35 & 4.41 s & 0.13 s \\
DT Large & 23.29 MP & 104 & 13.60 s & 0.13 s \\
\midrule
SZ Small & 0.75 MP & 6 & 0.69 s & 0.12 s \\
SZ Medium & 8.44 MP & 35 & 5.22 s & 0.15 s \\
SZ Large (Max) & 78.36 MP & 323 & 49.68 s & 0.15 s \\
\midrule
TCGA Small & 0.31 MP & 4 & 0.45 s & 0.11 s \\
TCGA Medium & 4.79 MP & 20 & 3.24 s & 0.16 s \\
TCGA Large & 37.86 MP & 154 & 24.60 s & 0.16 s \\
\bottomrule
\end{tabular*}
\end{table}

\section{\textcolor{black}{Refinement Sequences Across Base Segmenters}}
\label{sec:supp_base_groups}
\color{black}

\textcolor{black}{Table~\figtabref{\ref{tab:supp_base_groups_no_epochs}} details the class composition and refinement sequence for each base segmenter in Section~\figtabref{4.2}. Because group priority $\rho(G)$ depends on model-specific bidirectional confusion rates $E_{ab}$, both group composition and refinement order adapt to each model's error profile: ViT-Adapter, U-Net, FCN, and PIDNet all prioritize the ductal epithelial group $G_{\mathrm{A}}$ in Round~1, whereas PSPNet and SegFormer begin with the parenchymal group $G_{\mathrm{C}}$ and split tumor into the mixed separated group $G_{\mathrm{E}}$ while grouping PanIN and duct into $G_{\mathrm{F}}$.}

\begin{table}[!htb]
\centering
\caption{Class Composition and Refinement Order at Each Round $K$ Across Different Base Segmenters.}
\label{tab:supp_base_groups_no_epochs}
\footnotesize
\setlength{\tabcolsep}{2.5pt}
\renewcommand{\arraystretch}{1.15}
\color{black}
\begin{tabular*}{\columnwidth}{@{\extracolsep{\fill}}lccccc@{}}
\toprule
Method & \shortstack{Round\\1} & \shortstack{Round\\2} & \shortstack{Round\\3} & \shortstack{Round\\4} & $K^*$ \\
\midrule
U-Net~\modelcite{ronneberger2015unet} & $G_{\mathrm{A}}$ & $G_{\mathrm{B}}$ & $G_{\mathrm{C}}$ & $G_{\mathrm{D}}$ & 4 \\
FCN~\modelcite{long2015fcn} & $G_{\mathrm{A}}$ & $G_{\mathrm{B}}$ & $G_{\mathrm{D}}$ & $G_{\mathrm{C}}$ & 4 \\
PSPNet~\modelcite{zhao2017pspnet} & $G_{\mathrm{C}}$ & $G_{\mathrm{B}}$ & $G_{\mathrm{E}}$ & $G_{\mathrm{F}}$ & 4 \\
SegFormer~\modelcite{xie2021segformer} & $G_{\mathrm{C}}$ & $G_{\mathrm{F}}$ & $G_{\mathrm{E}}$ & $G_{\mathrm{B}}$ & 4 \\
PIDNet~\modelcite{xu2023pidnet} & $G_{\mathrm{A}}$ & $G_{\mathrm{C}}$ & $G_{\mathrm{B}}$ & $G_{\mathrm{D}}$ & 4 \\
ViT-Adapter~\modelcite{chen2023vitadapter} & $G_{\mathrm{A}}$ & $G_{\mathrm{B}}$ & $G_{\mathrm{C}}$ & $G_{\mathrm{D}}$ & 4 \\
\bottomrule
\end{tabular*}
\par\smallskip
\raggedright\scriptsize
$G_{\mathrm A}$: tumor, PanIN, duct (\textbf{merged});\quad
$G_{\mathrm B}$: background, fat, necrosis (\textbf{separated});\\
$G_{\mathrm C}$: acinar, islet (\textbf{separated});\quad
$G_{\mathrm D}$: vessel, nerve, collagen (\textbf{separated});\\
$G_{\mathrm E}$: tumor, vessel, nerve, collagen (\textbf{separated});\quad
$G_{\mathrm F}$: PanIN, duct (\textbf{merged}).
\end{table}

\section{\textcolor{black}{Adaptation Protocols for Comparison Methods}}
\label{sec:supp_adaptation}
\color{black}

\textcolor{black}{\textcolor{black}{Whenever training, fine-tuning, or hyperparameter tuning applies, competing methods in Table~\figtabref{\ref*{tab:refinement_comparison}} use exclusively the internal DT training and validation splits, with checkpoints or hyperparameters selected by DT validation mDice; all methods are evaluated unchanged on DT test, SZ, and TCGA under the unified 11-class protocol.}}

\paragraph{Multi-resolution pathology segmentation networks.}
\textcolor{black}{HookNet~\cite{vanrijthoven2021hooknet} and MFTrans~\cite{yang2025mftrans} are adapted to 11 classes and trained from scratch on DT following their official implementations, fusing multi-magnification context and restoring predictions to the native scale for evaluation.}

\paragraph{Pathology foundation segmentation models.}
\textcolor{black}{PathSegmentor~\cite{chen2026pathsegmentor} and BiomedParse~\cite{zhao2025biomedparse} are initialized from official pretrained weights and fine-tuned on DT using model-required input resolutions and fixed English text prompts for the 11 tissue classes. At inference, both follow their official text-prompted pipelines without using ground-truth spatial prompts, and restore outputs to native resolution. The Baseline (ViT-Adapter~\cite{chen2023vitadapter} initialized with pretrained UNI2-h weights~\cite{chen2024uni,mahmoodlab2025uni2} and an 11-class Mask2Former head~\cite{cheng2022mask2former}, trained on DT) provides the fixed initial probabilities $P^{(0)}$ and hard labels $Y^{(0)}$ for all refinement comparisons. When pairing HistoRefiner with PathSegmentor or BiomedParse, their frozen predictions serve as base outputs under the same frozen UNI2-h tokens and DT refinement protocol.}

\paragraph{Generic and foundation-model segmentation refiners.}
\textcolor{black}{Operating on the frozen Baseline outputs $P^{(0)}$ and $Y^{(0)}$, competing refiners follow three regimes:}

(1) \emph{\textcolor{black}{Training-free voting and post-processing.}} \textcolor{black}{\textcolor{black}{Unit Majority Vote and Unit Prob. Vote perform parameter-free intra-unit majority voting ($Y^{(0)}$) and mean probability aggregation ($P^{(0)}$) within each active group; since Rounds~2--4 use single-class \emph{separated} units, both act effectively on Round~1's \emph{merged} units.} DenseCRF~\cite{krahenbuhl2011densecrf} applies 10 mean-field iterations over ROI RGB images and $P^{(0)}$ with DT-validation-tuned parameters.}

(2) \emph{\textcolor{black}{Task-specific refiners trained on DT.}} \textcolor{black}{PPAC~\cite{wannenwetsch2020ppac} adapts its official probability-aware refinement architecture to 11 classes using RGB guidance and $P^{(0)}$. SegFix~\cite{yuan2020segfix} initializes from an ImageNet-pretrained HRNet-W48 and trains on DT boundary and direction supervision to replace boundary predictions with interior labels.}

(3) \emph{\textcolor{black}{Universal refiners with official pretrained weights.}} \textcolor{black}{CascadePSP~\cite{cheng2020cascadepsp}, SegRefiner-HR~\cite{wang2023segrefiner}, SAMRefiner~\cite{lin2025samrefiner}, and PromptMoE~\cite{price2026promptmoe} are evaluated directly with their official task-agnostic pretrained weights following their intended zero-shot usage, via class-wise binary mask refinement and multi-class fusion. CascadePSP refines class-wise connected components using its official scene-parsing fusion rule; SegRefiner-HR applies discrete diffusion refinement to cropped connected components; SAMRefiner derives spatial prompts automatically from predicted masks; and PromptMoE applies its official SAM-based mixture-of-experts prompting pipeline. For the latter three methods, uncovered pixels retain $Y^{(0)}$, single-mask pixels take that class, and overlapping candidates select the class with the highest initial probability $P^{(0)}$.}

\section{\textcolor{black}{Complete Segmentation Results for Each Tissue Class}}
\label{sec:supp_perclass}
\color{black}

\textcolor{black}{Tables~\figtabref{\ref{tab:comparison_dice}} and~\figtabref{\ref{tab:comparison_iou}} report the complete per-class Dice and IoU results on DT, SZ, and TCGA, respectively. Across all three cohorts, HistoRefiner delivers pronounced gains on the primary confusable ductal epithelial classes in Round~1 (tumor, PanIN, and duct) and consistent improvements on necrosis (+1.68--2.62~pp in Dice) and vessels (+0.10--1.02~pp) in subsequent rounds, while largely preserving accuracy on already strong classes (background, acinar, islet, fat, and collagen) via the $\mathrm{keep}$ action in the \emph{separated} branch. \textcolor{black}{The main minor trade-off occurs on TCGA nerve ($-1.47$~pp, $80.63\%\to 79.16\%$, vs.\ $+0.05$ and $-0.19$~pp on DT and SZ), where thin nerve bundles under external staining shifts are occasionally confused with adjacent collagen or vessels in Round~4, though overall TCGA mDice still rises by $+4.45$~pp.} In contrast, competing refiners such as SAMRefiner and PromptMoE suffer degradation across multiple tissue classes (e.g., duct, PanIN, and vessel).}

\begin{table*}[t]
\centering
\caption{Per-Class Dice Comparison Across Different Segmentation Methods on DT, SZ, and TCGA \textcolor{black}{(\%)}. \textcolor{black}{Bold indicates the best result in each column within each cohort.} \textcolor{black}{Methods prefixed with $+$ refine the frozen Baseline predictions.}}
\label{tab:comparison_dice}
\fontsize{7.2}{8.0}\selectfont
\setlength{\tabcolsep}{2pt}
\setlength{\aboverulesep}{1.2pt}
\setlength{\belowrulesep}{1.4pt}
\renewcommand{\arraystretch}{1.0}
\begin{tabular*}{\textwidth}{@{}p{100pt}*{12}{>{\centering\arraybackslash}p{\dimexpr(\textwidth-148pt)/12\relax}}@{}}
\toprule
\multicolumn{13}{l}{\textbf{DT (internal test)}} \\
\midrule
Method & \shortstack{Back-\\ground} & Tumor & Vessel & Acinar & Nerve & Fat & Islet & PanIN & Necrosis & Collagen & Duct & Mean \\
\midrule
HookNet~\modelcite{vanrijthoven2021hooknet} & 94.00 & 66.08 & 62.13 & 86.34 & 41.38 & 83.71 & 60.82 & 36.72 & 57.48 & 83.53 & 51.03 & 65.75 \\
MFTrans~\modelcite{yang2025mftrans} & 81.66 & 49.03 & 29.75 & 59.00 & 3.79 & 54.23 & 4.43 & 16.33 & 9.79 & 68.30 & 0.76 & 34.28 \\
PathSegmentor~\modelcite{chen2026pathsegmentor} & 93.68 & 69.28 & 72.57 & 87.73 & 87.90 & 82.56 & 75.33 & 38.25 & 55.79 & 87.66 & 53.22 & 73.09 \\
BiomedParse~\modelcite{zhao2025biomedparse} & \textbf{95.03} & 64.24 & 66.47 & 86.85 & 77.56 & \textbf{83.72} & 68.89 & 37.79 & 72.17 & 87.13 & 41.01 & 70.99 \\
Baseline & 94.63 & 68.63 & 78.85 & 89.94 & 90.49 & 80.99 & 75.62 & 49.31 & 72.30 & 87.78 & 57.25 & 76.89 \\
+ Unit Majority Vote & 94.63 & 67.84 & 78.85 & 89.94 & 90.49 & 80.99 & 75.62 & 47.24 & 72.30 & 87.78 & 57.92 & 76.69 \\
+ Unit Prob. Vote & 94.63 & 67.83 & 78.85 & 89.94 & 90.49 & 80.99 & 75.62 & 48.05 & 72.30 & 87.78 & 61.87 & 77.12 \\
+ DenseCRF~\modelcite{krahenbuhl2011densecrf} & 94.88 & 69.14 & \textbf{79.38} & 90.20 & 90.68 & 81.47 & \textbf{75.92} & 49.65 & 73.10 & 88.12 & 57.56 & 77.28 \\
+ PPAC~\modelcite{wannenwetsch2020ppac} & 94.69 & 67.98 & 79.03 & 89.52 & 90.31 & 80.65 & 75.67 & 50.07 & \textbf{75.20} & 87.75 & 57.99 & 77.17 \\
+ CascadePSP~\modelcite{cheng2020cascadepsp} & 94.65 & 69.56 & 79.06 & \textbf{90.32} & \textbf{91.82} & 81.80 & 75.57 & 49.63 & 72.82 & \textbf{88.22} & 56.34 & 77.25 \\
+ SegFix~\modelcite{yuan2020segfix} & 94.65 & 68.72 & 78.89 & 89.97 & 90.53 & 81.02 & 75.76 & 49.43 & 72.29 & 87.83 & 57.35 & 76.95 \\
+ SegRefiner-HR~\modelcite{wang2023segrefiner} & 94.45 & 68.99 & 79.27 & 90.24 & 84.82 & 81.26 & 74.25 & 49.47 & 72.47 & 87.40 & 56.07 & 76.25 \\
+ SAMRefiner~\modelcite{lin2025samrefiner} & 90.01 & 64.15 & 72.02 & 89.95 & 90.76 & 80.37 & 75.37 & 43.28 & 74.94 & 86.70 & 49.71 & 74.29 \\
+ PromptMoE~\modelcite{price2026promptmoe} & 93.55 & 68.04 & 74.23 & 90.30 & 88.82 & 82.72 & 72.33 & 46.65 & 73.01 & 87.98 & 45.03 & 74.79 \\
PathSegmentor \textcolor{black}{+ \textbf{Ours}} & 93.61 & \textbf{74.62} & 78.76 & 87.77 & 89.51 & 82.21 & 75.03 & \textbf{74.96} & 55.85 & 87.85 & 51.32 & 77.41 \\
BiomedParse \textcolor{black}{+ \textbf{Ours}} & 94.90 & 70.75 & 76.15 & 86.90 & 83.48 & 82.58 & 69.90 & 73.16 & 72.02 & 87.35 & 55.25 & 77.49 \\
Baseline \textcolor{black}{+ \textbf{Ours}} & 94.60 & 72.18 & 78.95 & 89.98 & 90.54 & 81.07 & 75.54 & 63.86 & 74.92 & 87.78 & \textbf{64.57} & \textbf{79.45} \\
\midrule
\multicolumn{13}{l}{\textbf{SZ (external test)}} \\
\midrule
Method & \shortstack{Back-\\ground} & Tumor & Vessel & Acinar & Nerve & Fat & Islet & PanIN & Necrosis & Collagen & Duct & Mean \\
\midrule
HookNet~\modelcite{vanrijthoven2021hooknet} & 81.89 & 44.46 & 36.10 & 77.36 & 36.42 & 70.65 & 16.72 & 25.08 & 31.68 & 81.15 & 16.38 & 47.08 \\
MFTrans~\modelcite{yang2025mftrans} & 74.94 & 29.05 & 20.12 & 28.19 & 5.44 & 33.33 & 1.91 & 24.76 & 8.80 & 57.01 & 0.15 & 25.79 \\
PathSegmentor~\modelcite{chen2026pathsegmentor} & 79.45 & 40.85 & 48.11 & 87.67 & 34.15 & 75.64 & 48.20 & 29.27 & 10.17 & 87.34 & 18.50 & 50.85 \\
BiomedParse~\modelcite{zhao2025biomedparse} & 89.35 & 59.04 & 67.29 & 89.72 & 67.39 & 81.11 & 63.28 & 26.43 & 65.64 & 88.26 & 33.93 & 66.49 \\
Baseline & 89.76 & 64.53 & 82.33 & 92.90 & 85.22 & 79.97 & 82.29 & 57.97 & 70.59 & 88.82 & 53.14 & 77.05 \\
+ Unit Majority Vote & 89.76 & 66.00 & 82.33 & 92.90 & 85.22 & 79.97 & 82.29 & 65.63 & 70.59 & 88.82 & 53.51 & 77.91 \\
+ Unit Prob. Vote & 89.76 & 66.00 & 82.32 & 92.90 & 85.22 & 79.97 & 82.29 & 66.42 & 70.59 & 88.82 & 55.97 & 78.20 \\
+ DenseCRF~\modelcite{krahenbuhl2011densecrf} & 89.91 & 64.37 & 82.49 & 93.17 & 85.07 & 80.01 & \textbf{82.53} & 58.35 & 70.76 & \textbf{88.95} & 53.40 & 77.18 \\
+ PPAC~\modelcite{wannenwetsch2020ppac} & 89.81 & 63.97 & 82.50 & 92.87 & 85.09 & 79.84 & 82.30 & 58.25 & 70.74 & 88.80 & 52.96 & 77.01 \\
+ CascadePSP~\modelcite{cheng2020cascadepsp} & 89.62 & 64.69 & 82.52 & \textbf{93.64} & \textbf{85.78} & 80.50 & 82.46 & 58.25 & 70.62 & 88.83 & 52.69 & 77.24 \\
+ SegFix~\modelcite{yuan2020segfix} & 89.77 & 64.51 & 82.37 & 92.92 & 85.30 & 80.12 & 82.49 & 58.00 & 70.58 & 88.85 & 53.17 & 77.10 \\
+ SegRefiner-HR~\modelcite{wang2023segrefiner} & 89.93 & 62.80 & 82.19 & 93.56 & 84.04 & 80.73 & 80.42 & 57.92 & 71.18 & 88.48 & 52.94 & 76.75 \\
+ SAMRefiner~\modelcite{lin2025samrefiner} & 85.24 & 60.36 & 74.10 & 93.42 & 84.57 & 78.63 & 79.44 & 40.92 & 69.82 & 86.90 & 38.55 & 71.99 \\
+ PromptMoE~\modelcite{price2026promptmoe} & 87.41 & 60.61 & 77.21 & 92.96 & 77.82 & 76.73 & 70.28 & 52.86 & \textbf{72.65} & 87.86 & 39.10 & 72.32 \\
PathSegmentor \textcolor{black}{+ \textbf{Ours}} & 81.92 & 44.30 & 63.76 & 88.19 & 47.41 & 78.93 & 51.53 & 39.39 & 43.34 & 87.25 & 40.44 & 60.59 \\
BiomedParse \textcolor{black}{+ \textbf{Ours}} & 89.62 & 63.12 & 71.49 & 89.91 & 79.07 & \textbf{81.41} & 66.45 & 65.24 & 66.96 & 88.42 & 53.76 & 74.13 \\
Baseline \textcolor{black}{+ \textbf{Ours}} & \textbf{90.08} & \textbf{67.57} & \textbf{83.35} & 92.90 & 85.03 & 79.94 & 82.31 & \textbf{78.09} & 72.27 & 88.89 & \textbf{64.81} & \textbf{80.48} \\
\midrule
\multicolumn{13}{l}{\textbf{TCGA (external test)}} \\
\midrule
Method & \shortstack{Back-\\ground} & Tumor & Vessel & Acinar & Nerve & Fat & Islet & PanIN & Necrosis & Collagen & Duct & Mean \\
\midrule
HookNet~\modelcite{vanrijthoven2021hooknet} & 92.04 & 32.60 & 26.69 & 64.51 & 34.20 & 56.35 & 7.14 & 13.46 & 18.92 & 80.07 & 26.56 & 41.14 \\
MFTrans~\modelcite{yang2025mftrans} & 88.79 & 27.32 & 12.50 & 25.96 & 1.17 & 16.04 & 15.93 & 14.93 & 11.34 & 76.78 & 0.43 & 26.47 \\
PathSegmentor~\modelcite{chen2026pathsegmentor} & 91.37 & 43.63 & 48.15 & 79.02 & 42.17 & 61.51 & 60.45 & 21.82 & 51.32 & 88.92 & 39.13 & 57.04 \\
BiomedParse~\modelcite{zhao2025biomedparse} & 93.08 & 52.39 & 56.61 & 83.85 & 49.28 & 76.20 & 57.06 & 24.47 & 64.02 & 88.81 & 40.98 & 62.43 \\
Baseline & 93.87 & 63.75 & 75.85 & 86.90 & 80.63 & 78.32 & 79.39 & 35.87 & 71.44 & 89.54 & 54.07 & 73.60 \\
+ Unit Majority Vote & 93.88 & 64.41 & 75.85 & 86.90 & 80.63 & 78.32 & 79.39 & 36.61 & 71.44 & 89.54 & 55.24 & 73.84 \\
+ Unit Prob. Vote & 93.88 & 64.42 & 75.85 & 86.90 & 80.63 & 78.32 & 79.39 & 36.66 & 71.44 & 89.54 & 55.16 & 73.84 \\
+ DenseCRF~\modelcite{krahenbuhl2011densecrf} & 94.01 & 63.73 & \textbf{76.93} & \textbf{87.30} & 80.94 & 78.75 & \textbf{80.33} & 35.96 & 71.63 & \textbf{89.81} & 54.61 & 74.00 \\
+ PPAC~\modelcite{wannenwetsch2020ppac} & 93.96 & 63.64 & 76.28 & 86.67 & 80.60 & 78.77 & 79.39 & 36.36 & 71.75 & 89.69 & 54.44 & 73.78 \\
+ CascadePSP~\modelcite{cheng2020cascadepsp} & 93.85 & 64.03 & 75.79 & 87.22 & \textbf{80.96} & 78.37 & 79.59 & 35.69 & 71.53 & 89.60 & 52.90 & 73.59 \\
+ SegFix~\modelcite{yuan2020segfix} & 93.88 & 63.82 & 75.88 & 86.93 & 80.68 & 78.50 & 79.50 & 35.94 & 71.47 & 89.58 & 54.07 & 73.66 \\
+ SegRefiner-HR~\modelcite{wang2023segrefiner} & 93.67 & 63.50 & 75.98 & 86.36 & 78.74 & 79.36 & 78.72 & 36.58 & 70.09 & 89.06 & 52.93 & 73.18 \\
+ SAMRefiner~\modelcite{lin2025samrefiner} & 87.50 & 61.23 & 72.02 & 86.28 & 79.84 & 76.63 & 79.04 & 29.97 & 69.77 & 88.63 & 38.64 & 69.96 \\
+ PromptMoE~\modelcite{price2026promptmoe} & 93.17 & 61.57 & 75.78 & 86.30 & 79.62 & 78.69 & 78.24 & 36.34 & 70.71 & 89.50 & 43.06 & 72.09 \\
PathSegmentor \textcolor{black}{+ \textbf{Ours}} & 90.75 & 57.36 & 61.29 & 80.25 & 55.14 & 71.04 & 66.42 & 45.82 & 56.45 & 88.88 & 57.56 & 66.45 \\
BiomedParse \textcolor{black}{+ \textbf{Ours}} & 93.33 & 59.63 & 63.92 & 85.13 & 59.29 & 78.80 & 63.49 & 41.68 & 62.91 & 88.85 & \textbf{57.60} & 68.60 \\
Baseline \textcolor{black}{+ \textbf{Ours}} & \textbf{94.16} & \textbf{73.56} & 76.78 & 86.90 & 79.16 & \textbf{79.37} & 79.36 & \textbf{69.81} & \textbf{74.02} & 89.48 & 55.99 & \textbf{78.05} \\
\bottomrule
\end{tabular*}
\end{table*}

\begin{table*}[t]
\centering
\caption{Per-Class IoU Comparison Across Different Segmentation Methods on DT, SZ, and TCGA \textcolor{black}{(\%)}. \textcolor{black}{Bold indicates the best result in each column within each cohort.} \textcolor{black}{Methods prefixed with $+$ refine the frozen Baseline predictions.}}
\label{tab:comparison_iou}
\fontsize{7.2}{8.0}\selectfont
\setlength{\tabcolsep}{2pt}
\setlength{\aboverulesep}{1.2pt}
\setlength{\belowrulesep}{1.4pt}
\renewcommand{\arraystretch}{1.0}
\begin{tabular*}{\textwidth}{@{}p{100pt}*{12}{>{\centering\arraybackslash}p{\dimexpr(\textwidth-148pt)/12\relax}}@{}}
\toprule
\multicolumn{13}{l}{\textbf{DT (internal test)}} \\
\midrule
Method & \shortstack{Back-\\ground} & Tumor & Vessel & Acinar & Nerve & Fat & Islet & PanIN & Necrosis & Collagen & Duct & Mean \\
\midrule
HookNet~\modelcite{vanrijthoven2021hooknet} & 88.67 & 49.34 & 45.07 & 75.96 & 26.09 & 71.98 & 43.70 & 22.49 & 40.33 & 71.72 & 34.26 & 51.78 \\
MFTrans~\modelcite{yang2025mftrans} & 69.00 & 32.48 & 17.47 & 41.84 & 1.93 & 37.20 & 2.26 & 8.89 & 5.15 & 51.86 & 0.38 & 24.41 \\
PathSegmentor~\modelcite{chen2026pathsegmentor} & 88.11 & 52.99 & 56.95 & 78.15 & 78.41 & 70.30 & 60.42 & 23.65 & 38.69 & 78.03 & 36.26 & 60.18 \\
BiomedParse~\modelcite{zhao2025biomedparse} & \textbf{90.53} & 47.32 & 49.77 & 76.76 & 63.35 & \textbf{72.01} & 52.54 & 23.30 & 56.46 & 77.19 & 25.79 & 57.73 \\
Baseline & 89.81 & 52.24 & 65.09 & 81.72 & 82.64 & 68.06 & 60.79 & 32.72 & 56.61 & 78.22 & 40.11 & 64.36 \\
+ Unit Majority Vote & 89.81 & 51.33 & 65.09 & 81.72 & 82.64 & 68.06 & 60.79 & 30.93 & 56.62 & 78.22 & 40.77 & 64.18 \\
+ Unit Prob. Vote & 89.81 & 51.32 & 65.09 & 81.72 & 82.64 & 68.06 & 60.79 & 31.62 & 56.62 & 78.22 & 44.79 & 64.61 \\
+ DenseCRF~\modelcite{krahenbuhl2011densecrf} & 90.26 & 52.84 & \textbf{65.80} & 82.16 & 82.94 & 68.73 & \textbf{61.18} & 33.02 & 57.61 & 78.77 & 40.41 & 64.88 \\
+ PPAC~\modelcite{wannenwetsch2020ppac} & 89.92 & 51.50 & 65.33 & 81.02 & 82.33 & 67.57 & 60.86 & 33.39 & \textbf{60.26} & 78.17 & 40.84 & 64.65 \\
+ CascadePSP~\modelcite{cheng2020cascadepsp} & 89.84 & 53.32 & 65.37 & \textbf{82.36} & \textbf{84.88} & 69.21 & 60.73 & 33.00 & 57.26 & \textbf{78.93} & 39.22 & 64.92 \\
+ SegFix~\modelcite{yuan2020segfix} & 89.84 & 52.35 & 65.15 & 81.77 & 82.70 & 68.09 & 60.98 & 32.82 & 56.61 & 78.30 & 40.21 & 64.44 \\
+ SegRefiner-HR~\modelcite{wang2023segrefiner} & 89.49 & 52.66 & 65.66 & 82.22 & 73.64 & 68.43 & 59.05 & 32.87 & 56.83 & 77.62 & 38.96 & 63.40 \\
+ SAMRefiner~\modelcite{lin2025samrefiner} & 81.84 & 47.22 & 56.27 & 81.74 & 83.09 & 67.18 & 60.47 & 27.62 & 59.92 & 76.52 & 33.07 & 61.36 \\
+ PromptMoE~\modelcite{price2026promptmoe} & 87.88 & 51.56 & 59.02 & 82.31 & 79.88 & 70.54 & 56.65 & 30.42 & 57.49 & 78.53 & 29.06 & 62.12 \\
PathSegmentor \textcolor{black}{+ \textbf{Ours}} & 87.99 & \textbf{59.52} & 64.96 & 78.21 & 81.01 & 69.80 & 60.04 & \textbf{59.95} & 38.74 & 78.34 & 34.52 & 64.82 \\
BiomedParse \textcolor{black}{+ \textbf{Ours}} & 90.30 & 54.73 & 61.49 & 76.83 & 71.64 & 70.33 & 53.72 & 57.68 & 56.27 & 77.54 & 38.17 & 64.43 \\
Baseline \textcolor{black}{+ \textbf{Ours}} & 89.75 & 56.47 & 65.22 & 81.79 & 82.71 & 68.17 & 60.70 & 46.91 & 59.90 & 78.23 & \textbf{47.68} & \textbf{67.05} \\
\midrule
\multicolumn{13}{l}{\textbf{SZ (external test)}} \\
\midrule
Method & \shortstack{Back-\\ground} & Tumor & Vessel & Acinar & Nerve & Fat & Islet & PanIN & Necrosis & Collagen & Duct & Mean \\
\midrule
HookNet~\modelcite{vanrijthoven2021hooknet} & 69.33 & 28.59 & 22.03 & 63.08 & 22.26 & 54.61 & 9.12 & 14.33 & 18.82 & 68.28 & 8.92 & 34.49 \\
MFTrans~\modelcite{yang2025mftrans} & 59.92 & 16.99 & 11.18 & 16.41 & 2.80 & 20.00 & 0.96 & 14.13 & 4.60 & 39.87 & 0.07 & 16.99 \\
PathSegmentor~\modelcite{chen2026pathsegmentor} & 65.91 & 25.67 & 31.67 & 78.05 & 20.59 & 60.83 & 31.75 & 17.14 & 5.36 & 77.52 & 10.19 & 38.61 \\
BiomedParse~\modelcite{zhao2025biomedparse} & 80.75 & 41.88 & 50.70 & 81.36 & 50.82 & 68.22 & 46.28 & 15.22 & 48.86 & 78.99 & 20.43 & 53.05 \\
Baseline & 81.43 & 47.63 & 69.96 & 86.74 & 74.24 & 66.62 & 69.91 & 40.82 & 54.54 & 79.90 & 36.18 & 64.36 \\
+ Unit Majority Vote & 81.43 & 49.25 & 69.96 & 86.74 & 74.24 & 66.62 & 69.91 & 48.84 & 54.55 & 79.90 & 36.53 & 65.27 \\
+ Unit Prob. Vote & 81.43 & 49.25 & 69.95 & 86.74 & 74.24 & 66.62 & 69.91 & 49.72 & 54.54 & 79.89 & 38.86 & 65.56 \\
+ DenseCRF~\modelcite{krahenbuhl2011densecrf} & 81.67 & 47.46 & 70.20 & 87.22 & 74.02 & 66.67 & \textbf{70.26} & 41.19 & 54.76 & \textbf{80.10} & 36.43 & 64.54 \\
+ PPAC~\modelcite{wannenwetsch2020ppac} & 81.51 & 47.03 & 70.21 & 86.69 & 74.06 & 66.44 & 69.93 & 41.09 & 54.73 & 79.85 & 36.02 & 64.32 \\
+ CascadePSP~\modelcite{cheng2020cascadepsp} & 81.20 & 47.81 & 70.25 & \textbf{88.04} & \textbf{75.11} & 67.37 & 70.15 & 41.09 & 54.58 & 79.90 & 35.77 & 64.66 \\
+ SegFix~\modelcite{yuan2020segfix} & 81.44 & 47.61 & 70.02 & 86.78 & 74.37 & 66.83 & 70.20 & 40.85 & 54.53 & 79.94 & 36.21 & 64.44 \\
+ SegRefiner-HR~\modelcite{wang2023segrefiner} & 81.70 & 45.78 & 69.77 & 87.91 & 72.47 & 67.69 & 67.25 & 40.76 & 55.25 & 79.34 & 36.00 & 63.99 \\
+ SAMRefiner~\modelcite{lin2025samrefiner} & 74.27 & 43.22 & 58.86 & 87.65 & 73.26 & 64.78 & 65.89 & 25.72 & 53.64 & 76.84 & 23.87 & 58.91 \\
+ PromptMoE~\modelcite{price2026promptmoe} & 77.64 & 43.48 & 62.88 & 86.84 & 63.69 & 62.24 & 54.17 & 35.93 & \textbf{57.05} & 78.35 & 24.30 & 58.78 \\
PathSegmentor \textcolor{black}{+ \textbf{Ours}} & 69.38 & 28.45 & 46.80 & 78.88 & 31.07 & 65.20 & 34.71 & 24.53 & 27.66 & 77.38 & 25.35 & 46.31 \\
BiomedParse \textcolor{black}{+ \textbf{Ours}} & 81.18 & 46.12 & 55.63 & 81.67 & 65.38 & \textbf{68.65} & 49.76 & 48.41 & 50.34 & 79.25 & 36.76 & 60.29 \\
Baseline \textcolor{black}{+ \textbf{Ours}} & \textbf{81.95} & \textbf{51.02} & \textbf{71.45} & 86.73 & 73.95 & 66.58 & 69.94 & \textbf{64.06} & 56.58 & 80.01 & \textbf{47.94} & \textbf{68.20} \\
\midrule
\multicolumn{13}{l}{\textbf{TCGA (external test)}} \\
\midrule
Method & \shortstack{Back-\\ground} & Tumor & Vessel & Acinar & Nerve & Fat & Islet & PanIN & Necrosis & Collagen & Duct & Mean \\
\midrule
HookNet~\modelcite{vanrijthoven2021hooknet} & 85.25 & 19.47 & 15.40 & 47.61 & 20.63 & 39.23 & 3.70 & 7.22 & 10.45 & 66.77 & 15.31 & 30.09 \\
MFTrans~\modelcite{yang2025mftrans} & 79.83 & 15.82 & 6.66 & 14.92 & 0.59 & 8.72 & 8.65 & 8.07 & 6.01 & 62.31 & 0.22 & 19.25 \\
PathSegmentor~\modelcite{chen2026pathsegmentor} & 84.11 & 27.90 & 31.71 & 65.32 & 26.72 & 44.42 & 43.31 & 12.25 & 34.52 & 80.04 & 24.32 & 43.15 \\
BiomedParse~\modelcite{zhao2025biomedparse} & 87.06 & 35.50 & 39.48 & 72.18 & 32.70 & 61.55 & 39.92 & 13.94 & 47.08 & 79.87 & 25.77 & 48.64 \\
Baseline & 88.45 & 46.79 & 61.09 & 76.83 & 67.54 & 64.36 & 65.82 & 21.86 & 55.57 & 81.06 & 37.05 & 60.58 \\
+ Unit Majority Vote & 88.46 & 47.50 & 61.09 & 76.83 & 67.55 & 64.36 & 65.82 & 22.40 & 55.57 & 81.06 & 38.16 & 60.80 \\
+ Unit Prob. Vote & 88.46 & 47.51 & 61.09 & 76.83 & 67.55 & 64.36 & 65.83 & 22.44 & 55.57 & 81.06 & 38.09 & 60.80 \\
+ DenseCRF~\modelcite{krahenbuhl2011densecrf} & 88.70 & 46.77 & \textbf{62.51} & \textbf{77.46} & 67.99 & 64.95 & \textbf{67.13} & 21.92 & 55.80 & \textbf{81.51} & 37.56 & 61.12 \\
+ PPAC~\modelcite{wannenwetsch2020ppac} & 88.61 & 46.67 & 61.66 & 76.48 & 67.51 & 64.98 & 65.83 & 22.22 & 55.94 & 81.30 & 37.40 & 60.78 \\
+ CascadePSP~\modelcite{cheng2020cascadepsp} & 88.40 & 47.09 & 61.02 & 77.34 & \textbf{68.01} & 64.43 & 66.10 & 21.72 & 55.68 & 81.16 & 35.96 & 60.63 \\
+ SegFix~\modelcite{yuan2020segfix} & 88.47 & 46.86 & 61.13 & 76.88 & 67.61 & 64.61 & 65.98 & 21.91 & 55.61 & 81.13 & 37.05 & 60.66 \\
+ SegRefiner-HR~\modelcite{wang2023segrefiner} & 88.10 & 46.52 & 61.27 & 76.00 & 64.94 & 65.78 & 64.91 & 22.38 & 53.95 & 80.28 & 35.99 & 60.01 \\
+ SAMRefiner~\modelcite{lin2025samrefiner} & 77.77 & 44.13 & 56.27 & 75.88 & 66.45 & 62.12 & 65.35 & 17.63 & 53.58 & 79.59 & 23.95 & 56.61 \\
+ PromptMoE~\modelcite{price2026promptmoe} & 87.21 & 44.48 & 61.00 & 75.90 & 66.14 & 64.86 & 64.26 & 22.21 & 54.69 & 81.00 & 27.43 & 59.02 \\
PathSegmentor \textcolor{black}{+ \textbf{Ours}} & 83.07 & 40.22 & 44.19 & 67.01 & 38.06 & 55.09 & 49.73 & 29.72 & 39.32 & 79.99 & 40.41 & 51.53 \\
BiomedParse \textcolor{black}{+ \textbf{Ours}} & 87.49 & 42.48 & 46.97 & 74.11 & 42.14 & 65.01 & 46.51 & 26.33 & 45.89 & 79.94 & \textbf{40.45} & 54.30 \\
Baseline \textcolor{black}{+ \textbf{Ours}} & \textbf{88.97} & \textbf{58.17} & 62.31 & 76.84 & 65.51 & \textbf{65.80} & 65.79 & \textbf{53.62} & \textbf{58.75} & 80.97 & 38.88 & \textbf{65.06} \\
\bottomrule
\end{tabular*}
\end{table*}

\section{\textcolor{black}{Additional Qualitative Visualizations}}
\label{sec:supp_qualitative}
\color{black}

\begin{figure*}[t]
\centering
\includegraphics[width=0.70\textwidth,pagebox=cropbox]{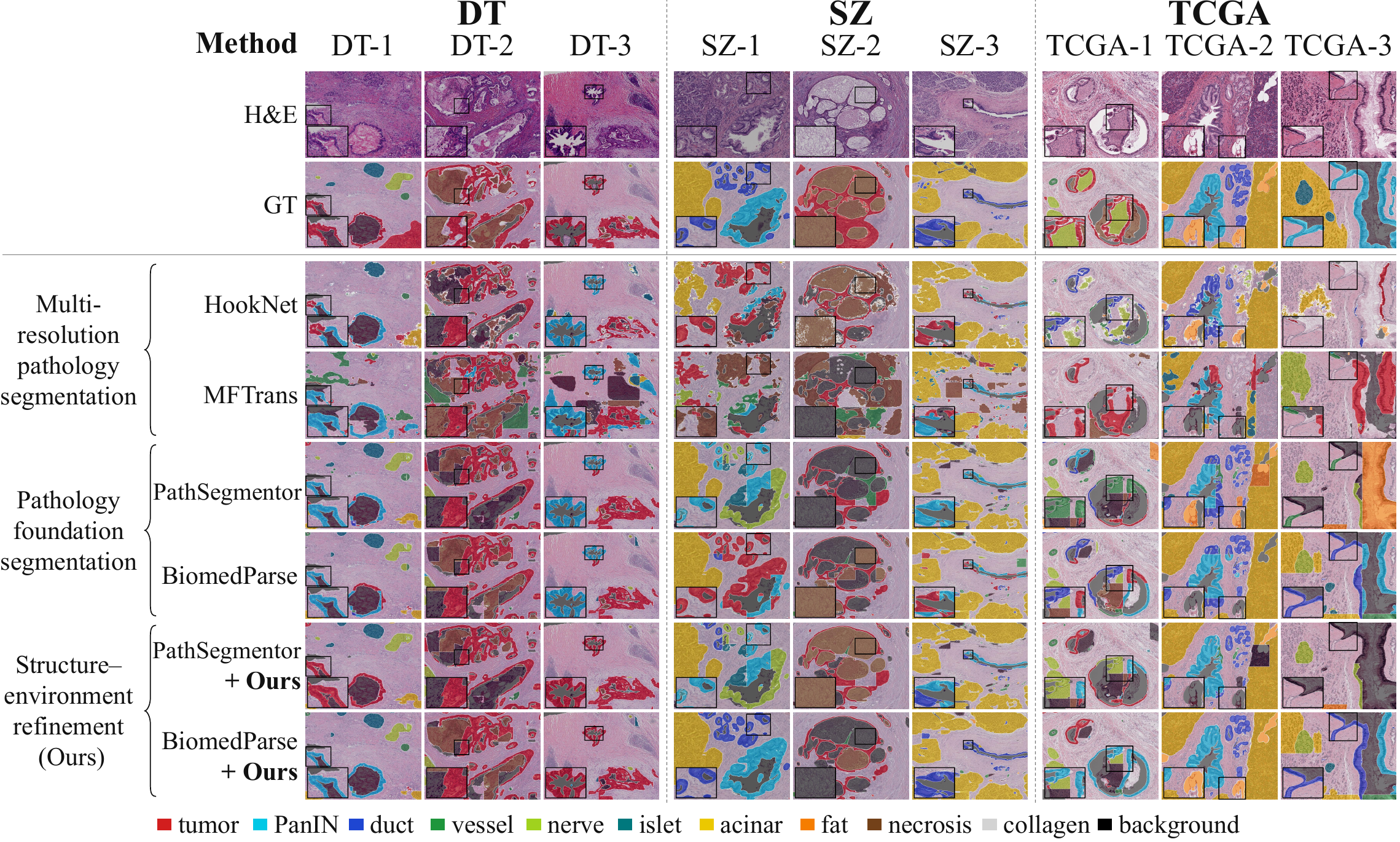}
\caption{Qualitative Comparison with Pathology Segmentation Models on DT, SZ, and TCGA.}
\label{fig:qualitative_appendix}
\end{figure*}

\begin{figure*}[t]
\centering
\includegraphics[width=0.70\textwidth,pagebox=cropbox]{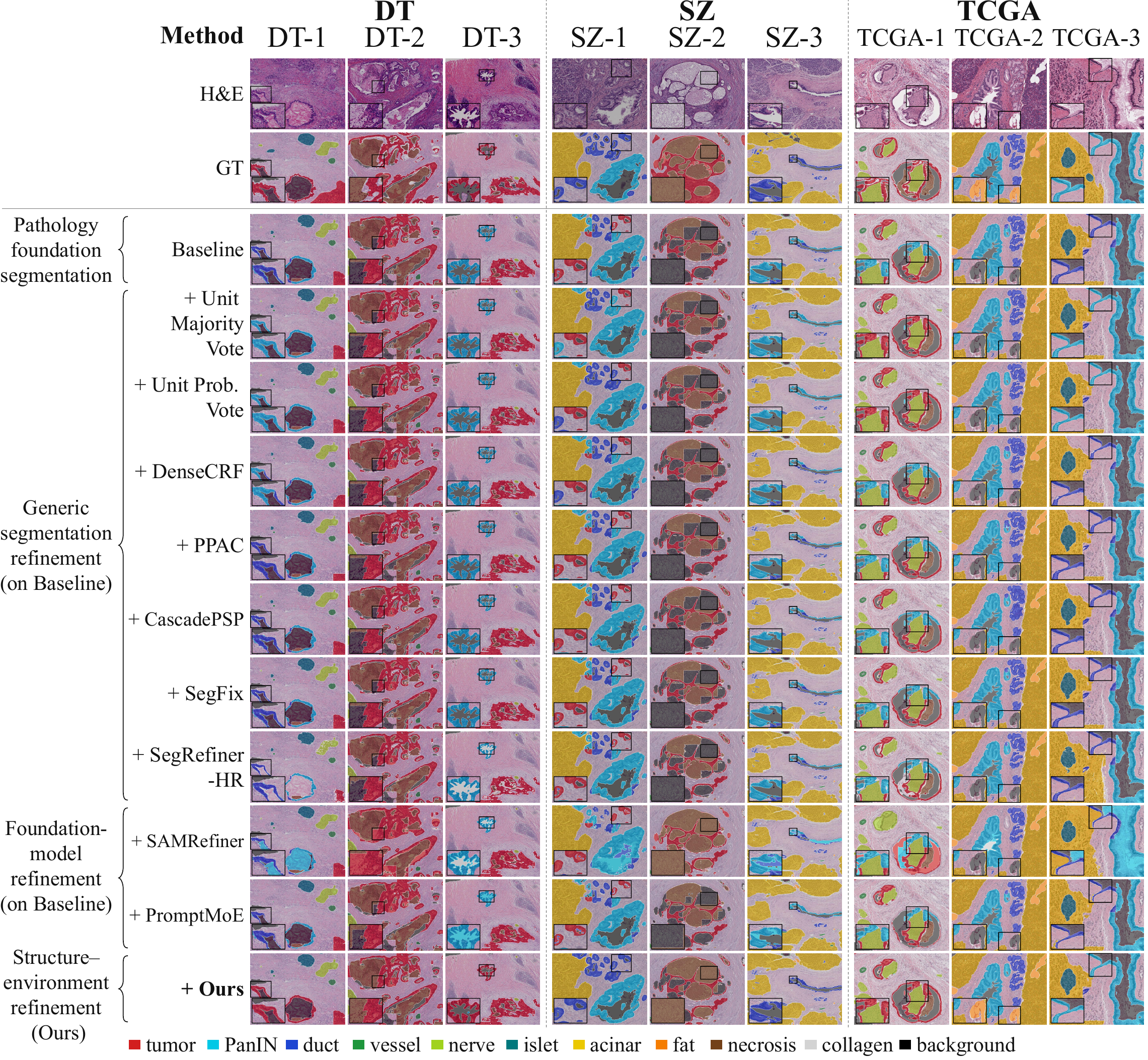}
\caption{Qualitative Comparison of Post-Hoc Refinement Methods on the Frozen Baseline on DT, SZ, and TCGA.}
\label{fig:qualitative_appendix_refinement}
\end{figure*}

Figures~\figtabref{\ref{fig:qualitative_appendix}} and~\figtabref{\ref{fig:qualitative_appendix_refinement}} compare pathology segmenters and Baseline refinement methods, respectively, on the same nine ROIs from DT, SZ, and TCGA. \textcolor{black}{Using the same tissue color legend as the main paper, these examples further illustrate consistent correction of cross-patch ductal boundary breaks and local class confusion across all three cohorts.}

\section{\textcolor{black}{Comparison with Overlapping Sliding-Window Inference}}
\label{sec:supp_overlap}
\color{black}

\textcolor{black}{We evaluate overlapping sliding-window inference on the frozen Baseline using $512\times512$ windows at stride $256$, averaging overlapping class probabilities before argmax. \textcolor{black}{DenseCRF applies $10$ mean-field iterations over reconstructed RGB ROIs using standard spatial defaults (Gaussian $s_{\mathrm{xy}}=3$, weight $3$; bilateral $s_{\mathrm{xy}}=80$) with DT-validation-selected bilateral color bandwidth and weight ($s_{\mathrm{rgb}}=5$, weight $5$),} whereas HistoRefiner directly refines the overlapping outputs using the same trained checkpoints without retraining. In Table~\figtabref{\ref{tab:supp_overlap}}, halving the stride improves Baseline mDice (+1.03--1.82~pp) yet still trails non-overlapping HistoRefiner across all cohorts (by 0.74--3.00~pp). Adding DenseCRF yields limited or slightly negative change ($-0.33$ to $+0.19$~pp), whereas applying HistoRefiner to overlapping predictions adds +2.13, +2.76, and +4.27~pp on DT, SZ, and TCGA, showing that it combines effectively with sliding-window inference for further performance gains.}

\section{\textcolor{black}{Cross-Organ Applicability on the TIGER Breast Cancer Benchmark}}
\label{sec:supp_tiger}
\color{black}

\textcolor{black}{On the \texttt{tissue-bcss} subset~\cite{amgad2019structured} of TIGER~\cite{rijthoven2026analysis}, we \textcolor{black}{partition the $151$ ROIs ($76/30/45$ train/val/test)} into $512\times512$ patches ($0.5\,\mu\text{m/pixel}$). We pair a frozen 7-class Baseline (UNI2-h + ViT-Adapter + Mask2Former, including \texttt{rest}) with frozen UNI2-h tokens, and evaluate over the $45$ test ROIs on the six well-defined tissue classes (Table~\figtabref{\ref{tab:supp_tiger_full}}). Evaluation masks are defined strictly by ground truth, excluding only \texttt{exclude} (label $0$) and \texttt{rest}; target-class pixels predicted as \texttt{rest} are retained as false negatives. Because in-situ tumor and healthy glands appear in only $10$ and $12$ of the $76$ training ROIs (vs.\ $75/76$ for invasive tumor), we introduce two lightweight imbalance adaptations: (1) two pathology-guided sequential groups, $G_1=\{$invasive tumor, in-situ tumor, healthy glands$\}$ and $G_2=\{$tumor-associated stroma, necrosis not in-situ, inflamed stroma$\}$ (updating units and context from $Y^{(1)}$), both routed to the \emph{separated} branch since each contains $\mathcal{C}_{\mathrm{stuff}}$ classes (confluent invasive carcinoma in $G_1$; stroma and necrosis in $G_2$); and (2) AdamW training (learning rate and weight decay $10^{-4}$, one ROI per step) with clipped ROI-balanced inverse-frequency soft-CE weights (bounded in $[0.5, 20]$) and an additive unit-mean log-probability prior from $P^{(0)}$ (using current-class probability for $\mathrm{keep}$) to stabilize scarce classes. Validation 6-class mDice improves progressively (65.87\%$\to$68.11\%$\to$68.24\%), retaining both groups ($K^*=2$), and reaches 64.53\% mDice (+2.94~pp; +2.05~pp mIoU) on the test set.}

\section{\textcolor{black}{Comparison with Direct Classifiers on Frozen UNI2-h Features}}
\label{sec:supp_uni_baselines}
\color{black}

\textcolor{black}{To test whether frozen foundation features with lightweight token classifiers suffice, we evaluate three direct classifiers on DT using the same $16\times16$ frozen $1536$-D UNI2-h tokens per $512\times512$ patch (each covering a $32\times32$ pixel cell): (1) \textbf{Linear Probe} ($1536\to11$), (2) a two-layer \textbf{MLP} ($1536\to256\to11$ with ReLU and dropout $0.2$), both supervised by each cell's majority ground-truth class and trained with cross-entropy and AdamW (checkpoints selected by validation mDice), and (3) \textbf{$k$NN} ($k=5$, cosine similarity) over $\ell_2$-normalized training tokens. Token predictions are projected back to their $32\times32$ pixel cells and evaluated under the same 11-class pixel-level protocol.}

\textcolor{black}{In Table~\figtabref{\ref{tab:uni_simple_heads}}, Linear Probe leads the direct token classifiers (75.23\% mDice, 62.07\% mIoU) yet trails both the dense ViT-Adapter Baseline (76.89\% mDice, 64.36\% mIoU) and Baseline + HistoRefiner (79.45\% mDice, 67.05\% mIoU; +4.22~pp mDice and +4.98~pp mIoU over Linear Probe). These results show that our gains do not stem solely from strong frozen foundation features, but also benefit substantially from dense segmentation and our cross-patch structure--environment refinement mechanism.}

\clearpage
\begin{table}[!htb]
\centering
\caption{\textcolor{black}{Comparison of Non-Overlapping (Stride 512) and Overlapping Sliding-Window (Stride 256) Inference on DT, SZ, and TCGA \textcolor{black}{(\%)}. \textcolor{black}{Bold indicates the best result within each inference setting.}}}
\label{tab:supp_overlap}
\fontsize{7.5}{8.8}\selectfont
\setlength{\tabcolsep}{1.5pt}
\renewcommand{\arraystretch}{1.15}
\color{black}
\begin{tabular*}{\columnwidth}{@{\extracolsep{\fill}}lrrrrrr@{}}
\toprule
& \multicolumn{2}{c}{DT} & \multicolumn{2}{c}{SZ} & \multicolumn{2}{c}{TCGA} \\
\cmidrule(lr){2-3}\cmidrule(lr){4-5}\cmidrule(l){6-7}
Method & mIoU & mDice & mIoU & mDice & mIoU & mDice \\
\midrule
\multicolumn{7}{@{}l}{\makebox[0pt][l]{\textit{Non-overlapping patch inference ($512\times512$, stride 512)}}} \\
Baseline & 64.36 & 76.89 & 64.36 & 77.05 & 60.58 & 73.60 \\
+ DenseCRF\textcolor{black}{~\modelcite{krahenbuhl2011densecrf}} & 64.88 & 77.28 & 64.54 & 77.18 & 61.12 & 74.00 \\
\textcolor{black}{+ \textbf{Ours}} & \textbf{67.05} & \textbf{79.45} & \textbf{68.20} & \textbf{80.48} & \textbf{65.06} & \textbf{78.05} \\
\midrule
\multicolumn{7}{@{}l}{\makebox[0pt][l]{\textit{Overlapping sliding-window inference ($512\times512$, stride 256)}}} \\
\textcolor{black}{Overlapping Baseline} & 66.65 & 78.71 & 65.74 & 78.08 & 62.37 & 75.05 \\
+ DenseCRF\textcolor{black}{~\modelcite{krahenbuhl2011densecrf}} & 66.93 & 78.90 & 65.34 & 77.75 & 62.61 & 75.20 \\
\textcolor{black}{+ \textbf{Ours}} & \textbf{68.90} & \textbf{80.84} & \textbf{68.82} & \textbf{80.84} & \textbf{66.81} & \textbf{79.32} \\
\bottomrule
\end{tabular*}
\end{table}

\begin{table}[!htb]
\centering
\caption{\textcolor{black}{Per-Class Segmentation Results on the TIGER Breast Cancer Test Set ($45$ Test ROIs, \%). \textcolor{black}{Bold indicates the best IoU and Dice in each row.}}}
\label{tab:supp_tiger_full}
\fontsize{7.5}{8.8}\selectfont
\setlength{\tabcolsep}{1.5pt}
\renewcommand{\arraystretch}{1.15}
\color{black}
\begin{tabular*}{\columnwidth}{@{\extracolsep{\fill}}lrrrr@{}}
\toprule
& \multicolumn{2}{c}{Baseline} & \multicolumn{2}{c}{+ \textbf{Ours}} \\
\cmidrule(lr){2-3}\cmidrule(lr){4-5}
Class & \textcolor{black}{IoU} & \textcolor{black}{Dice} & \textcolor{black}{IoU} & \textcolor{black}{Dice} \\
\midrule
Invasive tumor & \textcolor{black}{67.75} & \textcolor{black}{80.77} & \textcolor{black}{\textbf{67.84}} & \textcolor{black}{\textbf{80.84}} \\
Tumor-associated stroma & \textcolor{black}{\textbf{64.99}} & \textcolor{black}{\textbf{78.78}} & \textcolor{black}{64.94} & \textcolor{black}{78.75} \\
\textcolor{black}{In-situ tumor} & \textcolor{black}{19.39} & \textcolor{black}{32.49} & \textcolor{black}{\textbf{21.72}} & \textcolor{black}{\textbf{35.69}} \\
Healthy glands & \textcolor{black}{13.02} & \textcolor{black}{23.03} & \textcolor{black}{\textbf{23.18}} & \textcolor{black}{\textbf{37.64}} \\
\textcolor{black}{Necrosis not in-situ} & \textcolor{black}{\textbf{64.36}} & \textcolor{black}{\textbf{78.32}} & \textcolor{black}{64.00} & \textcolor{black}{78.05} \\
Inflamed stroma & \textcolor{black}{61.48} & \textcolor{black}{76.14} & \textcolor{black}{\textbf{61.61}} & \textcolor{black}{\textbf{76.25}} \\
\midrule
Mean & \textcolor{black}{48.50} & \textcolor{black}{61.59} & \textcolor{black}{\textbf{50.55}} & \textcolor{black}{\textbf{64.53}} \\
\bottomrule
\end{tabular*}
\end{table}

\begin{table}[!htb]
\centering
\caption{Performance Comparison with UNI2-h Feature-Based Baselines \textcolor{black}{(\%)}. \textcolor{black}{Bold indicates the best result in each column.}}
\label{tab:uni_simple_heads}
\footnotesize
\setlength{\tabcolsep}{3pt}
\renewcommand{\arraystretch}{1.15}
\color{black}
\begin{tabular*}{\columnwidth}{@{\extracolsep{\fill}}lrrrr@{}}
\toprule
& \multicolumn{2}{c}{Validation} & \multicolumn{2}{c}{Test} \\
\cmidrule(lr){2-3}\cmidrule(l){4-5}
Method & \textcolor{black}{mIoU} & \textcolor{black}{mDice} & \textcolor{black}{mIoU} & \textcolor{black}{mDice} \\
\midrule
UNI2-h (Linear Probe) & \textcolor{black}{60.00} & \textcolor{black}{73.29} & \textcolor{black}{62.07} & \textcolor{black}{75.23} \\
UNI2-h (MLP) & \textcolor{black}{59.23} & \textcolor{black}{72.71} & \textcolor{black}{61.05} & \textcolor{black}{74.42} \\
UNI2-h (\textcolor{black}{$k$NN}) & \textcolor{black}{48.60} & \textcolor{black}{63.34} & \textcolor{black}{51.67} & \textcolor{black}{66.36} \\
\midrule
\textcolor{black}{Baseline} & \textcolor{black}{61.63} & \textcolor{black}{74.53} & \textcolor{black}{64.36} & \textcolor{black}{76.89} \\
\textcolor{black}{Baseline +} \textbf{Ours} & \textcolor{black}{\textbf{64.16}} & \textcolor{black}{\textbf{76.75}} & \textcolor{black}{\textbf{67.05}} & \textcolor{black}{\textbf{79.45}} \\
\bottomrule
\end{tabular*}
\end{table}

\end{document}